\documentclass{article}
\usepackage{arxiv}
\usepackage[T1]{fontenc}
\usepackage{etoolbox}
\usepackage{microtype}
\usepackage{amsmath,amssymb,amsthm,mathtools}
\usepackage{booktabs}
\usepackage{array}
\usepackage{graphicx}
\usepackage{tikz}
\usetikzlibrary{arrows.meta,positioning,shapes.geometric,fit,calc}
\usepackage{xcolor}
\usepackage{hyperref}

\definecolor{ink}{RGB}{30,41,59}
\definecolor{navy}{RGB}{24,62,120}
\definecolor{teal}{RGB}{15,118,110}
\definecolor{slate}{RGB}{82,92,108}
\definecolor{amber}{RGB}{180,83,9}
\definecolor{softgray}{RGB}{245,246,248}

\hypersetup{
  colorlinks=true,
  linkcolor=navy,
  citecolor=navy,
  urlcolor=navy,
  pdftitle={Token-Efficient Reasoning in Large Language Models: Understanding, Methods, and Evaluation},
  pdfauthor={Lihao Zhuang, Wei Chen, Delu Zeng}, pdfsubject={Survey on Token-Efficient Reasoning in Large Language Models}, pdfkeywords={Large Reasoning Models, Token-Efficient Reasoning, Chain-of-Thought Compression, Overthinking, Underthinking, Redundancy Detection, Latent Reasoning, Adaptive Reasoning, Looped Transformers}
}

\theoremstyle{definition}
\newtheorem{definition}{Definition}

\newcommand{\cmark}{\checkmark}
\newcommand{\pmark}{$\circ$}
\newcommand{\xmark}{--}

\title{Token-Efficient Reasoning in Large Language Models:\\
Understanding, Methods, and Evaluation}
\renewcommand{\shorttitle}{Token-Efficient Reasoning in Large Language Models}
\author{Lihao Zhuang \And Wei Chen \And Delu Zeng}
\date{}

\makeatletter
\ifx\@author\@empty
  \patchcmd{\@maketitle}
    {\begin{tabular}[t]{c}\bf\rule{\z@}{24\p@}\@author\end{tabular}}
    {}{}{\PackageWarning{survey}{Could not remove empty author row}}
\fi
\ifx\@date\@empty
  \patchcmd{\@maketitle}
    {\vskip 0.4in \@minus 0.1in \center{\@date}}
    {}{}{\PackageWarning{survey}{Could not remove empty date row}}
\fi
\makeatother

\begin{document}
\maketitle

\begin{abstract}
Large Reasoning Models trained with reinforcement learning and long Chain-of-Thought supervision perform well on mathematics, formal logic, programming, and scientific tasks, but their reasoning traces frequently become longer and more repetitive than accuracy gains justify. This survey reviews single-trajectory methods for maintaining or improving accuracy with fewer output tokens, counting both reasoning and answer tokens while setting aside parallel test-time scaling, serving-system optimizations, multi-model routing, tool-augmented agents, and readability analyses. We first review empirical causes of inefficiency, including overthinking, underthinking, training-induced length bias, limits on self-correction, redundancy-detection criteria, and token utility. For explicit methods, we separate two distinct dimensions: process efficiency controls how much explicit thinking a model performs, and representation efficiency changes the form of intermediate steps. We then cover implicit and latent reasoning methods, where output-token counts alone do not capture internal computation and must be read alongside latent depth, FLOPs, and latency. Covering literature through December 2026, we summarize evaluation metrics, reported accuracy--length trade-offs, multimodal extensions, and open evaluation problems.
\end{abstract}


% ============================================================
% Section 1: Introduction
% ============================================================
\section{Introduction}

Chain-of-Thought (CoT) prompting showed that eliciting intermediate reasoning steps greatly improves Large Language Model (LLM) accuracy on multi-step arithmetic, commonsense, and symbolic tasks \cite{wei2022cot}. More recently, outcome-verified reinforcement learning (e.g., DeepSeek-R1 \cite{deepseek2025r1}, Kimi k1.5 \cite{kimi2025k15}, and hybrid-thinking models such as Qwen3 \cite{qwen2025qwen3}) showed that scaling explicit deliberation yields strong performance on competition mathematics, programming, and scientific reasoning. Yet as reasoning traces stretch to thousands of tokens, longer chains increasingly show diminishing, and sometimes negative, marginal returns. Recent studies document widespread overthinking, where models repeatedly verify trivial steps, re-derive already-correct answers, or oscillate between candidate solutions well after sufficient information has been accumulated \cite{chen2024overthinking}, alongside analogous deliberation loops in interactive settings \cite{cuadron2025danger}.

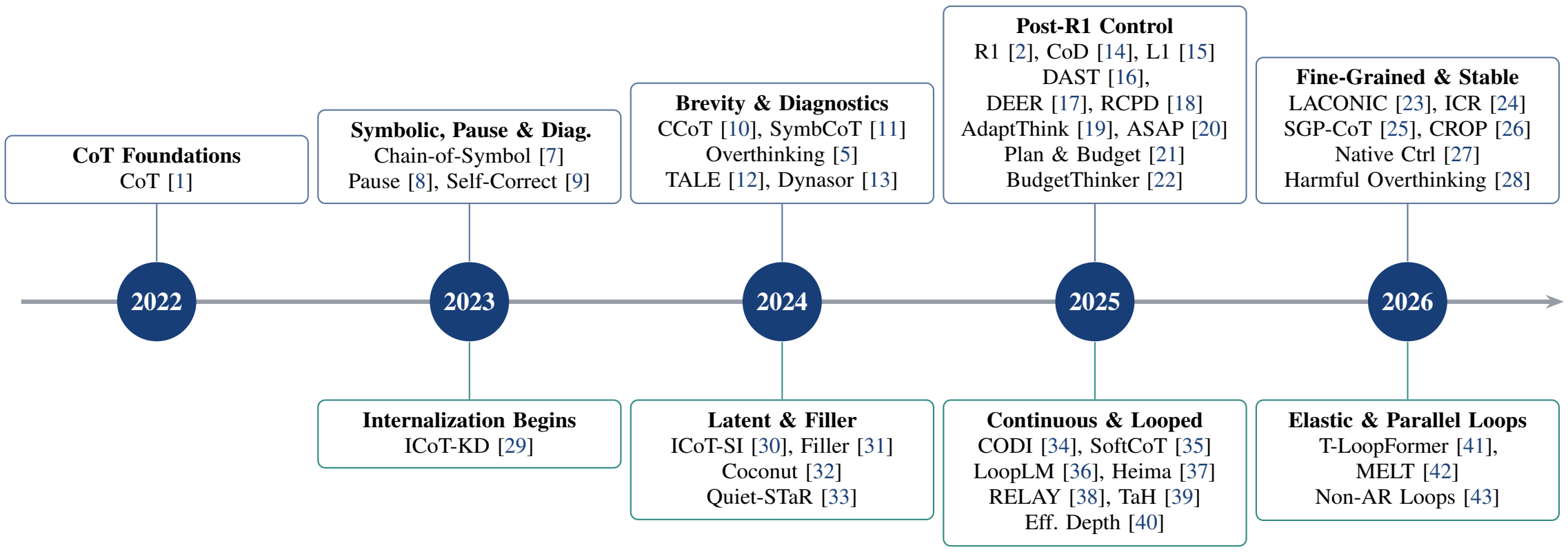
\begin{figure}[!htbp]
\centering
\begin{tikzpicture}[
  yearnode/.style={circle, fill=navy, text=white, font=\scriptsize\bfseries, minimum size=0.76cm, inner sep=1pt},
  evbox/.style={rectangle, rounded corners=2pt, draw=navy!70, fill=white, font=\tiny, align=center, inner sep=3.2pt, text width=2.68cm},
  latbox/.style={rectangle, rounded corners=2pt, draw=teal!85, fill=white, font=\tiny, align=center, inner sep=3.2pt, text width=2.68cm}
]
  \draw[line width=1.2pt, slate!60, -{Stealth[length=5pt]}] (-0.4,0) -- (14.4,0);

  \node[yearnode] (y22) at (0.9,0) {2022};
  \node[yearnode] (y23) at (3.9,0) {2023};
  \node[yearnode] (y24) at (6.9,0) {2024};
  \node[yearnode] (y25) at (9.9,0) {2025};
  \node[yearnode] (y26) at (12.9,0) {2026};

  \node[evbox, above=0.55cm of y22] (e22) {\textbf{CoT Foundations}\\CoT \cite{wei2022cot}};
  \node[evbox, above=0.55cm of y23] (e23) {\textbf{Symbolic, Pause \& Diag.}\\Chain-of-Symbol \cite{hu2023cos}\\Pause \cite{goyal2024pause}, Self-Correct \cite{huang2024selfcorrect}};
  \node[evbox, above=0.55cm of y24] (e24) {\textbf{Brevity \& Diagnostics}\\CCoT \cite{renze2024concise}, SymbCoT \cite{xu2024symbcot}\\Overthinking \cite{chen2024overthinking}\\TALE \cite{han2024tale}, Dynasor \cite{fu2024dynasor}};
  \node[evbox, above=0.55cm of y25] (e25) {\textbf{Post-R1 Control}\\R1 \cite{deepseek2025r1}, CoD \cite{xu2025cod}, L1 \cite{aggarwal2025l1}\\DAST \cite{shen2025dast}, \mbox{DEER~\cite{fu2025deer}}, RCPD \cite{wei2025rcpd}\\AdaptThink \cite{zhang2025adaptthink}, ASAP \cite{zeng2025asap}\\Plan \& Budget \cite{lin2026planbudget}\\\mbox{BudgetThinker~\cite{wen2026budgetthinker}}};
  \node[evbox, above=0.55cm of y26] (e26) {\textbf{Fine-Grained \& Stable}\\LACONIC \cite{liu2026laconic}, ICR \cite{wang2026icr}\\SGP-CoT \cite{ma2026sgpcot}, CROP \cite{shah2026crop}\\Native Ctrl \cite{huang2026nativecontrol}\\Harmful Overthinking \cite{caldarella2026harmful}};

  \node[latbox, below=0.55cm of y23] (l23) {\textbf{Internalization Begins}\\ICoT-KD \cite{deng2023icotkd}};
  \node[latbox, below=0.55cm of y24] (l24) {\textbf{Latent \& Filler}\\ICoT-SI \cite{deng2024implicit}, Filler \cite{pfau2024filler}\\Coconut \cite{hao2024coconut}\\Quiet-STaR \cite{zelikman2024quietstar}};
  \node[latbox, below=0.55cm of y25] (l25) {\textbf{Continuous \& Looped}\\CODI \cite{shen2025codi}, SoftCoT \cite{xu2025softcot}\\LoopLM \cite{zhu2025looplm}, Heima \cite{shen2025heima}\\RELAY \cite{yu2025relay}, TaH \cite{fu2025tah}\\Eff.\ Depth \cite{saunshi2025looped}};
  \node[latbox, below=0.55cm of y26] (l26) {\textbf{Elastic \& Parallel Loops}\\\mbox{T-LoopFormer~\cite{yu2026tloopformer}}, MELT \cite{vendrell2026melt}\\Non-AR Loops \cite{garcia2026loops}};

  \foreach \y/\e in {y22/e22,y23/e23,y24/e24,y25/e25,y26/e26}
    \draw[thin, navy!70] (\y.north) -- (\e.south);
  \foreach \y/\l in {y23/l23,y24/l24,y25/l25,y26/l26}
    \draw[thin, teal!80] (\y.south) -- (\l.north);
\end{tikzpicture}
\caption{Evolution of token-efficient reasoning from explicit CoT prompting in 2022 through symbolic representations, overthinking diagnostics, post-R1 length control, adaptive hybrid policies, and looped or parallel latent computation through December 2026. Timeline positions follow each paper's first public release year.}
\label{fig:timeline}
\end{figure}

Hardware- and kernel-level inference optimizations (quantization, KV-cache eviction, speculative decoding, and serving schedulers) lower the cost per token. This survey examines \textbf{token-efficient reasoning} at the behavioral, algorithmic, and representational layers. Figure~\ref{fig:timeline} traces how the literature progressed from foundational CoT prompting in 2022, through symbolic notations and early implicit internalization in 2023--2024, to post-R1 diagnostics, early exit, adaptive mode switching, length-controlled reinforcement learning, adaptive hybrid policies, and looped latent computation through December 2026.

We organize the survey around how LLMs can achieve comparable or superior reasoning performance using fewer output tokens, addressing three questions:
\begin{enumerate}\setlength{\itemsep}{2pt}\setlength{\parskip}{1pt}
  \item What is token efficiency in LLM reasoning?
  \item Why do LLMs suffer from low token efficiency during training and inference?
  \item How can models improve token efficiency across reasoning processes, representations, and latent computation?
\end{enumerate}

\subsection{Relation to Existing Surveys}
Four recent surveys examine efficient reasoning from different perspectives. In \emph{Stop Overthinking}, Sui et al.~\cite{sui2025stop} organize methods by optimization locus (model-based, output-based, and input-based) and cover small-model reasoning and training data. Wang et al.~\cite{wang2025economy} adopt a broad resource-allocation view spanning test-time scaling, routing, and length optimization in \emph{Harnessing the Reasoning Economy}. Zhu and Li~\cite{zhu2025concise} divide techniques into training-free versus training-based paradigms and highlight verbosity and trigger-rate metrics in \emph{Towards Concise and Adaptive Thinking in Large Reasoning Models}. Finally, Shen et al.~\cite{shen2026latentsurvey} provide a dedicated deep dive into implicit and latent CoT in \emph{A Comprehensive Survey on Latent Chain-of-Thought Reasoning}. Table~\ref{tab:survey_comp} compares scope across seven dimensions. Our focus is single-trajectory token optimization rather than routing or test-time-scaling catalogs: separating \emph{process} from \emph{representation}, comparing redundancy-detection criteria, and evaluating \emph{implicit and latent reasoning} with respect to actual compute cost.

\begin{table}[!htbp]
\centering
\small
\setlength{\tabcolsep}{5.5pt}
\caption{Scope comparison across recent efficient-reasoning surveys. Here \cmark\ denotes primary focus, \pmark\ partial coverage, and \xmark\ outside scope.}
\label{tab:survey_comp}
\begin{tabular}{lcccc}
\toprule
\textbf{Dimension} & \textbf{Sui~\cite{sui2025stop}} & \textbf{Wang~\cite{wang2025economy}} & \textbf{Zhu~\cite{zhu2025concise}} & \textbf{Shen~\cite{shen2026latentsurvey}} \\
\midrule
Explicit control (training-free \& -based) & \cmark & \cmark & \cmark & \xmark \\
Routing / test-time scaling expansion & \pmark & \cmark & \pmark & \xmark \\
Explicit (process + repr.) \& latent taxonomy & \xmark & \xmark & \xmark & \xmark \\
9 redundancy detection criteria analysis & \pmark & \pmark & \pmark & \xmark \\
Counterfactual redundancy definition & \xmark & \xmark & \xmark & \xmark \\
Unreadable / symbolic / filler discrete CoT & \pmark & \pmark & \pmark & \pmark \\
Latent compute analysis (steps \& FLOPs) & \xmark & \xmark & \xmark & \pmark \\
\bottomrule
\end{tabular}
\end{table}

% ============================================================
% Section 2: Scope, Definitions, and Methodology
% ============================================================
\section{Scope, Definitions, and Survey Methodology}

\subsection{Pareto Efficiency and Cost Decomposition}
Evaluating reasoning efficiency requires balancing task accuracy against output cost without rewarding either overly brief wrong answers or needlessly long traces. Given a task distribution $\mathcal{D}$, a reasoning policy $\pi$, a reward or accuracy functional $R(x,\pi)$, and a reasoning cost functional $C(x,\pi)$, token-efficient reasoning admits two dual formulations:
\begin{align}
\max_{\pi}\; \mathbb{E}_{x \sim \mathcal{D}}\bigl[R(x,\pi)\bigr] &\quad \text{s.t.} \quad \mathbb{E}_{x \sim \mathcal{D}}\bigl[C(x,\pi)\bigr] \leq B, \label{eq:budget} \\
\min_{\pi}\; \mathbb{E}_{x \sim \mathcal{D}}\bigl[C(x,\pi)\bigr] &\quad \text{s.t.} \quad \mathbb{E}_{x \sim \mathcal{D}}\bigl[R(x,\pi)\bigr] \geq \tau. \label{eq:perf}
\end{align}
Here $B$ denotes an expected resource budget and $\tau$ denotes a minimum acceptable performance threshold. The Lagrange multiplier associated with the budget constraint acts as the \emph{shadow price} of reasoning, quantifying the marginal accuracy exchanged per additional unit of compute \cite{wan2026shadowprice}. A method constitutes a genuine efficiency improvement only when it shifts or moves favorably along the empirical Pareto frontier.

For \textbf{explicit reasoning}, including unreadable discrete tokens, we set $C(x,\pi) = T_{\mathrm{output}}$, decomposed into
\begin{equation}
T_{\mathrm{output}} = T_{\mathrm{reasoning}} + T_{\mathrm{answer}}.
\label{eq:token_decomp}
\end{equation}
Counting both reasoning and final answer tokens prevents apparent scratchpad reductions from shifting verbosity into the final answer. By contrast, \textbf{implicit and latent reasoning}, covered in Section~\ref{sec:latent}, performs intermediate computation inside continuous hidden states rather than vocabulary space, so $T_{\mathrm{output}}$ alone masks internal forward-pass expenditure. Sections~\ref{sec:process} and~\ref{sec:unreadable} therefore track $T_{\mathrm{reasoning}}$, $T_{\mathrm{answer}}$, and $T_{\mathrm{output}}$ (with step count as a secondary cue), whereas Section~\ref{sec:latent} tracks explicit tokens, latent iteration steps ($k$ continuous-thought steps or $r$ recurrent loops), FLOPs, and wall-clock latency together.

\subsection{Multi-Granularity Hierarchy}
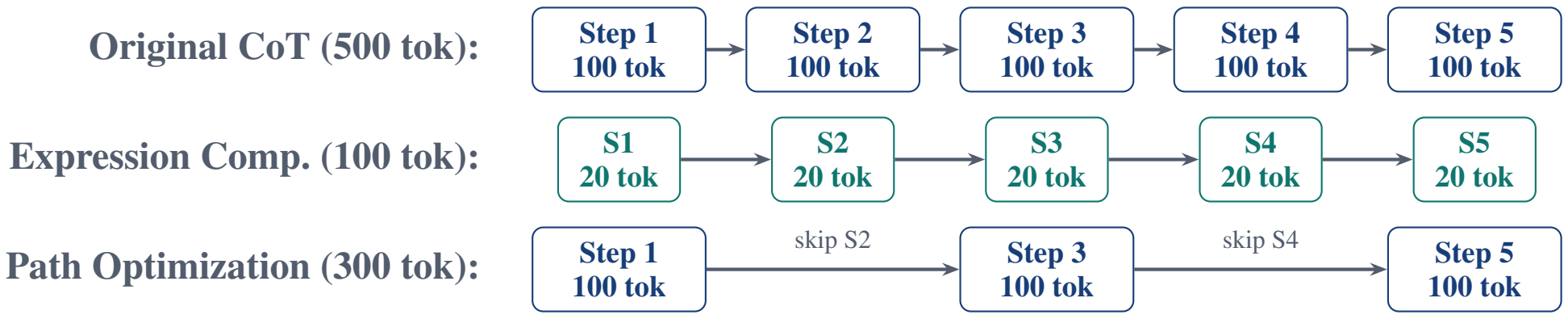
\begin{figure}[!htbp]
\centering
\begin{tikzpicture}[
  stepbox/.style={rectangle, rounded corners=2.5pt, draw=navy, fill=white, minimum height=0.6cm, font=\scriptsize\bfseries, text=navy, align=center},
  compbox/.style={rectangle, rounded corners=2.5pt, draw=teal, fill=white, minimum height=0.6cm, font=\scriptsize\bfseries, text=teal, align=center},
  lbl/.style={font=\footnotesize\bfseries, text=slate, anchor=east},
  arr/.style={-{Stealth[length=4pt]}, thick, slate}
]
  \node[lbl] (l1) at (0, 1.8) {Original CoT (500 tok):};
  \node[stepbox, minimum width=1.42cm, right=0.3cm of l1] (o1) {Step 1\\100 tok};
  \node[stepbox, minimum width=1.42cm, right=0.32cm of o1] (o2) {Step 2\\100 tok};
  \node[stepbox, minimum width=1.42cm, right=0.32cm of o2] (o3) {Step 3\\100 tok};
  \node[stepbox, minimum width=1.42cm, right=0.32cm of o3] (o4) {Step 4\\100 tok};
  \node[stepbox, minimum width=1.42cm, right=0.32cm of o4] (o5) {Step 5\\100 tok};
  \draw[arr] (o1)--(o2); \draw[arr] (o2)--(o3); \draw[arr] (o3)--(o4); \draw[arr] (o4)--(o5);

  \node[lbl] (l2) at (0, 0.9) {Expression Comp.\ (100 tok):};
  \node[compbox, minimum width=1.0cm] (c1) at (o1 |- l2) {S1\\20 tok};
  \node[compbox, minimum width=1.0cm] (c2) at (o2 |- l2) {S2\\20 tok};
  \node[compbox, minimum width=1.0cm] (c3) at (o3 |- l2) {S3\\20 tok};
  \node[compbox, minimum width=1.0cm] (c4) at (o4 |- l2) {S4\\20 tok};
  \node[compbox, minimum width=1.0cm] (c5) at (o5 |- l2) {S5\\20 tok};
  \draw[arr] (c1)--(c2); \draw[arr] (c2)--(c3); \draw[arr] (c3)--(c4); \draw[arr] (c4)--(c5);

  \node[lbl] (l3) at (0, 0.0) {Path Optimization (300 tok):};
  \node[stepbox, minimum width=1.42cm] (p1) at (o1 |- l3) {Step 1\\100 tok};
  \node[stepbox, minimum width=1.42cm] (p3) at (o3 |- l3) {Step 3\\100 tok};
  \node[stepbox, minimum width=1.42cm] (p5) at (o5 |- l3) {Step 5\\100 tok};
  \draw[arr] (p1) -- node[above, font=\tiny, text=slate]{skip S2} (p3);
  \draw[arr] (p3) -- node[above, font=\tiny, text=slate]{skip S4} (p5);
\end{tikzpicture}
\caption{Conceptual distinction between \emph{expression compression}, which uses fewer tokens per step, and \emph{path optimization}, which skips intermediate steps along the reasoning trajectory. Here S1--S5 denote compressed counterparts of Steps~1--5. Skipping intermediate steps preserves equivalence only when skipped steps carry no uncompensated downstream dependencies.}
\label{fig:granularity}
\end{figure}

Token savings arise through distinct mechanisms depending on which level of the trace a method targets. As illustrated in Figure~\ref{fig:granularity}, \emph{expression compression} emits fewer tokens per step while preserving the underlying chain, whereas \emph{path optimization} skips intermediate steps entirely. At the finest scale, token-level approaches drop or substitute low-importance tokens (e.g., TokenSkip \cite{xia2025tokenskip}), while step-level methods condense prose inside a single derivation step (e.g., CoD \cite{xu2025cod}). Moving up to multi-step blocks, thought-level compression summarizes finished reasoning chunks inside the active context, as in LightThinker \cite{zhang2025lightthinker}, and trajectory-level control halts post-solution verification or backtracking loops once certainty plateaus, as in DEER \cite{fu2025deer} and O1-Pruner \cite{luo2025o1pruner}. At the coarsest explicit scale, problem-level routing allocates deliberation depth or skips CoT altogether per instance, as in DAST \cite{shen2025dast} and AdaptThink \cite{zhang2025adaptthink}. Independent of these five levels, representation-level methods replace verbose natural language with symbols, code notation, cross-lingual mixes, or continuous latent vectors \cite{hu2023cos,hao2024coconut}.

\subsection{Survey Methodology and Inclusion Boundaries}
We survey token-efficient reasoning papers posted on arXiv under \texttt{cs.CL}, \texttt{cs.AI}, and \texttt{cs.LG}, and published at major NLP and machine learning venues including ACL, EMNLP, ICML, ICLR, NeurIPS, COLM, and TMLR through December 2026. Candidate works were identified through thematic searches covering overthinking, underthinking, CoT compression, adaptive thinking, length-controlled reinforcement learning, and latent reasoning, supplemented by citation tracing from foundational CoT papers and related surveys \cite{sui2025stop,wang2025economy,zhu2025concise,shen2026latentsurvey}. We prioritize representative peer-reviewed contributions and widely cited preprints that directly illuminate behavioral mechanisms, explicit optimization techniques, or compute-aware implicit architectures.

We \textbf{include} LRMs such as DeepSeek-R1, QwQ, and Qwen3 as well as general-purpose LLMs performing CoT reasoning; explicit natural-language, compressed, symbolic, and unreadable discrete CoT; single-trajectory dynamic budget control through early exit, reflection suppression, mode switching, and thinking-free inference; training methods targeting inference-time token efficiency via SFT, preference optimization, RL length control, and distillation; mechanistic diagnostics; and a brief cross-modal extension. We \textbf{exclude} test-time scaling expansion such as Best-of-$N$, self-consistency, tree search, Monte Carlo Tree Search, and parallel sampling, along with multi-model routing or cascading, external tool-use, retrieval-augmented generation, agentic orchestration, system-level inference acceleration such as quantization, KV-cache eviction, and speculative decoding, and readability or interpretability cost analyses. Unlike post-hoc KV-cache eviction, we retain reasoning- and architecture-level memory mechanisms (LightThinker's thought compression \cite{zhang2025lightthinker} and loop-shared caches in T-LoopFormer \cite{yu2026tloopformer} and MELT \cite{vendrell2026melt}) because they directly affect token and latent-depth efficiency. Diagnostic works from adjacent settings, such as agentic overthinking \cite{cuadron2025danger} or tool-assisted code prompting \cite{chen2023pot}, are cited only as conceptual or mechanistic background rather than as in-scope optimization methods. Primary evaluation tasks cover mathematics via GSM8K \cite{cobbe2021gsm8k}, MATH \cite{hendrycks2021math}, MATH-500 \cite{lightman2023letsverify}, and AIME; formal logic via ProntoQA \cite{saparov2023prontoqa} and ProsQA \cite{hao2024coconut}; programming via BigCodeBench \cite{zhuo2025bigcodebench}; and scientific QA via GPQA \cite{rein2024gpqa}, alongside secondary commonsense and multi-hop QA benchmarks.

% ============================================================
% Section 3: Understanding Inefficient Reasoning
% ============================================================
\section{Understanding Inefficient Reasoning}

Designing reliable token-efficient methods requires first understanding why inefficiency arises and how redundancy can be separated from productive computation. Below we review behavioral, trajectory, semantic, and distributional evidence spanning empirical pathologies, optimization-induced verbosity, redundancy-detection criteria, and token utility.

\subsection{Overthinking, Verification Loops, and Self-Correction Limits}
Chen et al.~\cite{chen2024overthinking} formalized the \emph{overthinking} phenomenon in o1-like LRMs using elementary arithmetic such as $2+3=?$ and competition math problems, showing that models spend a large fraction of their token budget generating redundant alternative solutions after already deriving the correct answer, a pattern known as \emph{post-solution redundancy}. They distinguish \emph{outcome efficiency}, defined as the proportion of tokens spent up to the first correct solution, from \emph{process efficiency}, which measures the diversity and non-redundancy of subsequent solution attempts. As contextual background, Cuadron et al.~\cite{cuadron2025danger} document analogous reasoning-loop pathologies in interactive settings where excessive internal deliberation undermines decisive action.

Excessive reflection and unnecessary verification amplify this waste. Without external feedback, LLMs struggle to self-correct intrinsic errors and often flip right answers to wrong ones or oscillate between candidates \cite{huang2024selfcorrect}. Intermediate probes such as Dynasor \cite{fu2024dynasor} and DEER \cite{fu2025deer} trace much of this overhead to \emph{early answer emergence}: models assign high certainty to the eventual answer well before the closing thinking delimiter, so later ``Wait'' and ``Alternatively'' cycles add little on easy and medium problems. Trajectory-dynamics analysis across Qwen3 and DeepSeek-R1 motivates RCPD \cite{wei2025rcpd}, which cuts token usage by up to 44\% on AIME and GPQA without hurting accuracy. Still, not all overthinking is harmless waste. Caldarella et al.~\cite{caldarella2026harmful} distinguish \emph{verbose overthinking} (redundant post-solution steps that leave correctness unchanged) from \emph{harmful overthinking}, where non-monotonic trajectories drift away from a correct intermediate state, particularly in free-form tasks; trimming length alone does not consistently remove the latter. Longer chains can degrade accuracy even without obvious loops: error accumulation creates a finite optimal CoT length tied to model capability and task hardness \cite{wu2025moreisless}, test-time compute exhibits \emph{inverse scaling} under distractors, overfamiliar framings, and spurious correlations \cite{gema2025inverse}, and shorter chains can beat longer ones on both accuracy and cost \cite{hassid2025dontoverthink}.

\subsection{Training-Induced Verbosity and GRPO Length Bias}
Post-training itself reinforces overthinking. Under pure outcome rewards, longer rollouts on hard problems correlate with higher odds of eventually reaching a correct final answer, encouraging \emph{reasoning saturation} where models grow more verbose over training. Liu et al.~\cite{liu2025drgrpo} identify an explicit optimization bias in standard Group Relative Policy Optimization (GRPO)~\cite{shao2024deepseekmath}. Normalizing policy gradients by sequence length $1/|o_i|$ unintentionally reduces the penalty applied to longer incorrect responses while favoring shorter correct ones, pushing wrong outputs to grow longer. Their unbiased variant, \textbf{Dr.\ GRPO} \cite{liu2025drgrpo}, removes length normalization and advantage standard-deviation scaling to curb wrong-response verbosity directly. Similarly, Decoupled Clip and Dynamic sAmpling Policy Optimization (DAPO) \cite{yu2025dapo} shows how overlong reward shaping and dynamic sampling stabilize response lengths during large-scale RL training.

\subsection{Underthinking and Premature Abandonment}
Reducing tokens without maintaining trajectory coherence introduces the opposite risk, \textbf{underthinking}, defined as prematurely abandoning promising reasoning paths before exploring them fully \cite{wang2025underthinking}. Wang et al.~\cite{wang2025underthinking} show that incorrect o1-like traces on hard math problems frequently contain an early valid thought that is dropped in favor of unproductive detours. They quantify this inefficiency over $N$ incorrect responses using the underthinking score
\begin{equation}
\xi_{\mathrm{UT}} = \frac{1}{N} \sum_{i=1}^{N} \left(1 - \frac{\hat{T}_i}{T_i}\right),
\label{eq:underthinking}
\end{equation}
where $T_i$ is the total token length of response $i$ and $\hat{T}_i$ is the token offset of its first correct thought, with $\hat{T}_i = T_i$ when no correct thought appears. Elevated $\xi_{\mathrm{UT}}$ indicates substantial token waste spent switching away from viable lines of thought, marking the lower boundary of the underthinking--appropriate thinking--overthinking spectrum.

\subsection{Redundancy Categories and Detection Criteria}
At a coarse level, redundancy spans lexical/syntactic filler, semantic or computational repetition, dead-end logical exploration, low-yield reflective verification, post-solution continuation, and task-level mismatch where long CoT is applied to trivial queries. Table~\ref{tab:redundancy_map} maps these categories to the primary optimization families reviewed in Sections~\ref{sec:process}--\ref{sec:latent}.

Determining rigorously whether a specific span is redundant is far subtler than observing length alone. Comparing two correct trajectories of 10,000 and 2,000 tokens does not prove that 8,000 tokens in the longer trace are wasted, because extra verification may raise reliability under stochastic sampling, and removing a single token alters the downstream autoregressive distribution. Existing studies therefore approximate redundancy through nine detection paradigms spanning surface traces, internal states, and causal estimators.

The simplest detectors rely only on surface traces. Fixed or quantile length caps \cite{aggarwal2025l1,hou2025thinkprune} treat difficulty and verbosity alike, while lexical or semantic similarity detectors \cite{chen2024overthinking} can mislabel purposeful re-checking as duplicate text. Answer-based truncation marks everything after the first correct answer \cite{chen2024overthinking,wang2025underthinking}; because it needs oracle labels and ignores whether later checks stabilize stochastic sampling, it is mainly an offline diagnostic.

Other criteria inspect internal model states or approximate causal impact. During decoding, confidence-based probing \cite{fu2024dynasor,fu2025deer} stops once a tentative answer passes a certainty threshold, and entropy-based probing \cite{cgrs2025} tracks drops in predictive uncertainty, though both can misfire on overconfident or stylistically predictable errors. Information-based scoring uses token importance or perplexity \cite{xia2025tokenskip,zeng2025asap}, which can miss low-surprisal tokens that anchor later steps. Closer to causal necessity, ablation-based removal \cite{deng2024implicit,munkhbat2025selftrain} and counterfactual state intervention \cite{huang2024selfcorrect} test whether deleting a span or altering a branch changes accuracy, at high evaluation cost and with non-additive effects across coupled steps. Utility-based value estimators \cite{shen2025dast,luo2025o1pruner} avoid post-hoc sweeps by weighing expected reward gain against token cost, but depend on accurate online predictions before the final answer is seen.

\begin{table}[!htbp]
\centering
\small
\setlength{\tabcolsep}{7pt}
\caption{Mapping from broad redundancy categories to primary optimization families. Here \cmark\ denotes a primary target, \pmark\ partial or indirect targeting, and \xmark\ not directly targeted.}
\label{tab:redundancy_map}
\begin{tabular}{lcccc}
\toprule
\textbf{Redundancy Category} & \textbf{Brevity / Draft} & \textbf{Early Exit} & \textbf{Adaptive / RL} & \textbf{Rep.\ / Latent} \\
\midrule
Lexical / Syntactic & \cmark & \xmark & \pmark & \cmark \\
Semantic / Computational & \pmark & \xmark & \cmark & \cmark \\
Logical / Exploratory & \xmark & \pmark & \cmark & \cmark \\
Reflective / Verification & \xmark & \cmark & \cmark & \pmark \\
Post-solution & \xmark & \cmark & \cmark & \xmark \\
Task-level & \pmark & \pmark & \cmark & \cmark \\
\bottomrule
\end{tabular}
\end{table}

Writing $R$ as shorthand under the reward functional $R(x,\pi)$ of Eqs.~\eqref{eq:budget}--\eqref{eq:perf} for the downstream task reward of completing a partial reasoning context $c$:
\begin{definition}[Counterfactual Redundancy]
Given a reasoning context $c$, an intermediate token or reasoning span $s$ is \emph{counterfactually redundant} at tolerance $\epsilon \ge 0$ if removing or bypassing $s$ preserves the conditional expected task reward within $\epsilon$, i.e.,
\begin{equation}
\mathbb{E}[R \mid c] - \mathbb{E}[R \mid c \setminus s] \leq \epsilon
\label{eq:cf_redundancy}
\end{equation}
while lowering expected output cost $C$. Operational heuristics such as confidence spikes, entropy drops, and first-correct-answer offsets serve as imperfect online estimators of Eq.~\eqref{eq:cf_redundancy} rather than definitions of redundancy in themselves. Because Eq.~\eqref{eq:cf_redundancy} specifies a single-span intervention conditioned on a fixed context $c$, redundancy is generally non-additive across multiple spans. Jointly removing two individually redundant spans can breach the $\epsilon$ tolerance whenever they provide overlapping support for downstream steps.
\end{definition}

\subsection{Token Utility and Information Density}
Binary redundancy labels ignore how much progress each emitted token contributes. Efficiency can instead be framed through the reasoning value delivered per token:
\begin{equation}
\eta_{\mathrm{token}} = \frac{\mathbb{E}[R(x, \pi)]}{\mathbb{E}[T_{\mathrm{output}}(x, \pi)]},
\qquad
U(t, \Delta t) = \frac{P(t + \Delta t) - P(t)}{\Delta t},
\label{eq:utility}
\end{equation}
where $P(t)$ denotes expected task accuracy at token budget $t$. Naive ratio metrics such as $\eta_{\mathrm{token}}$ over-reward ultra-short lucky guesses with poor absolute accuracy, which motivates asymmetric composites such as the Accuracy--Efficiency Score (AES) \cite{luo2025o1pruner} defined in Eq.~\eqref{eq:aes}. Estimating marginal utility $U(t, \Delta t)$ online is further complicated by delayed payoff, because foundational setup tokens such as variable definitions, problem decomposition, or lemma selection produce negligible immediate accuracy lift until later synthesis steps integrate them. Empirically, tracking flip events along individual reasoning trajectories, Zhou et al.~\cite{zhou2026whenmore} show that marginal utility turns negative on AIME beyond roughly 12K tokens as correct-to-incorrect flips overtake recoveries, while Hasan et al.~\cite{hasan2026whendoes} distinguish discovery from execution to explain why short-budget success rates alone poorly predict when extended reasoning helps.

% ============================================================
% Section 4: Two-Dimensional Taxonomy
% ============================================================
\section{Taxonomy of Token-Efficient Reasoning}

\begin{figure}[!htbp]
\centering
\begin{tikzpicture}[
  hdr/.style={rectangle, rounded corners=2.5pt, text=white, font=\scriptsize\bfseries, align=center, inner sep=4.5pt, minimum height=0.68cm},
  nodebox/.style={rectangle, rounded corners=2pt, fill=white, font=\tiny, align=center, inner sep=3.5pt, text width=4.68cm, minimum height=1.14cm}
]
  % Root banner
  \node[hdr, fill=ink, minimum width=14.6cm] (root) at (0, 3.25)
    {Token-Efficient Reasoning in Large Language Models};

  % Pillar headers (explicit white link color so Sec. refs are crisp)
  \node[hdr, fill=navy, minimum width=4.6cm] (p1) at (-5.0, 2.1)
    {Process Efficiency (Sec.~5)};
  \node[hdr, fill=teal, minimum width=4.6cm] (p2) at (0.0, 2.1)
    {Representation Eff.\ (Sec.~6)};
  \node[hdr, fill=slate, minimum width=4.6cm] (p3) at (5.0, 2.1)
    {Implicit / Latent (Sec.~7)};

  \draw[-{Stealth[length=4pt]}, thick, slate] (root.south) -- ++(0,-0.25) -| (p1.north);
  \draw[-{Stealth[length=4pt]}, thick, slate] (root.south) -- (p2.north);
  \draw[-{Stealth[length=4pt]}, thick, slate] (root.south) -- ++(0,-0.25) -| (p3.north);

  % Column 1: Process Efficiency
  \node[nodebox, draw=navy!80, anchor=north] (c1a) at ([yshift=-0.30cm]p1.south)
    {\textbf{Prompt Budgeting \& Brevity}\\[1.5pt]CCoT \cite{renze2024concise}, Constrained-CoT \cite{nayab2024ccot}\\TALE \cite{han2024tale}, CROP \cite{shah2026crop}\\Plan \& Budget \cite{lin2026planbudget}};
  \node[nodebox, draw=navy!80, anchor=north] (c1b) at ([yshift=-0.22cm]c1a.south)
    {\textbf{Early Exit \& Reflection Supp.}\\[1.5pt]Dynasor \cite{fu2024dynasor}, DEER \cite{fu2025deer}\\CGRS \cite{cgrs2025}};
  \node[nodebox, draw=navy!80, anchor=north] (c1c) at ([yshift=-0.22cm]c1b.south)
    {\textbf{Adaptive / Mode Switching}\\[1.5pt]NoThinking \cite{ma2025nothinking}, DAST \cite{shen2025dast}\\AdaptThink \cite{zhang2025adaptthink}, \mbox{Thinkless~\cite{fang2025thinkless}}\\Stable Adapt.\ \cite{xu2026stableadaptive}, Qwen3 \cite{qwen2025qwen3}};
  \node[nodebox, draw=navy!80, anchor=north] (c1d) at ([yshift=-0.22cm]c1c.south)
    {\textbf{Length-Aware SFT \& RL}\\[1.5pt]Self-Train \cite{munkhbat2025selftrain}, O1-Pruner \cite{luo2025o1pruner}\\L1 \cite{aggarwal2025l1}, ThinkPrune \cite{hou2025thinkprune}\\CoT-Valve \cite{ma2025cotvalve}, LACONIC \cite{liu2026laconic}\\ICR \cite{wang2026icr}, Native Ctrl \cite{huang2026nativecontrol}\\BudgetThinker \cite{wen2026budgetthinker}};

  % Column 2: Representation Efficiency
  \node[nodebox, draw=teal!85, anchor=north] (c2a) at ([yshift=-0.30cm]p2.south)
    {\textbf{Telegraphic / Draft Style}\\[1.5pt]Chain of Draft \cite{xu2025cod}\\Sketch-of-Thought \cite{aytes2025sot}};
  \node[nodebox, draw=teal!85, anchor=north] (c2b) at ([yshift=-0.22cm]c2a.south)
    {\textbf{Token / Chunk Compression}\\[1.5pt]TokenSkip \cite{xia2025tokenskip}, ASAP \cite{zeng2025asap}\\SGP-CoT \cite{ma2026sgpcot}, LightThinker \cite{zhang2025lightthinker}};
  \node[nodebox, draw=teal!85, anchor=north] (c2c) at ([yshift=-0.22cm]c2b.south)
    {\textbf{Symbolic \& Code Notations}\\[1.5pt]Chain-of-Symbol \cite{hu2023cos}\\SymbCoT \cite{xu2024symbcot} {\tiny (cf.\ PoT syntax)}};
  \node[nodebox, draw=teal!85, anchor=north] (c2d) at ([yshift=-0.22cm]c2c.south)
    {\textbf{Cross-Lingual \& Discrete Tokens}\\[1.5pt]MUL/$L^2$ \cite{chen2025multilingual}, Lang-Mix \cite{son2025langmixed}, Multi-PRM \cite{wang2025multilingualprm}\\Pause \cite{goyal2024pause}, Quiet-STaR \cite{zelikman2024quietstar}, Filler \cite{pfau2024filler}};

  % Column 3: Implicit / Latent
  \node[nodebox, draw=slate!85, anchor=north] (c3a) at ([yshift=-0.30cm]p3.south)
    {\textbf{Explicit $\to$ Implicit Distill.}\\[1.5pt]ICoT-KD \cite{deng2023icotkd}\\ICoT-SI \cite{deng2024implicit}};
  \node[nodebox, draw=slate!85, anchor=north] (c3b) at ([yshift=-0.22cm]c3a.south)
    {\textbf{Continuous Thought}\\[1.5pt]Coconut \cite{hao2024coconut}, CODI \cite{shen2025codi}\\SoftCoT \cite{xu2025softcot}};
  \node[nodebox, draw=slate!85, anchor=north] (c3c) at ([yshift=-0.22cm]c3b.south)
    {\textbf{Dense \& Looped Depth}\\[1.5pt]CompCoT-Dense \cite{cheng2024ccot}, Saunshi \cite{saunshi2025looped}\\Recurrent \cite{geiping2025recurrent}, RELAY \cite{yu2025relay}\\LoopLM \cite{zhu2025looplm}, TaH \cite{fu2025tah}\\T-LoopFormer \cite{yu2026tloopformer}, MELT \cite{vendrell2026melt}\\Non-AR Loops \cite{garcia2026loops}};
  \node[nodebox, draw=slate!85, anchor=north] (c3d) at ([yshift=-0.22cm]c3c.south)
    {\textbf{Internalized / Hidden}\\[1.5pt]SIM-CoT \cite{wei2025simcot}\\Heima \cite{shen2025heima}};
\end{tikzpicture}
\caption{Dual-axis explicit taxonomy contrasting process efficiency and representation efficiency, alongside implicit and latent reasoning (Section~\ref{sec:latent}), which is evaluated jointly via explicit tokens, latent steps $k/r$, FLOPs, and latency in Table~\ref{tab:latent_audit}.}
\label{fig:taxonomy}
\end{figure}
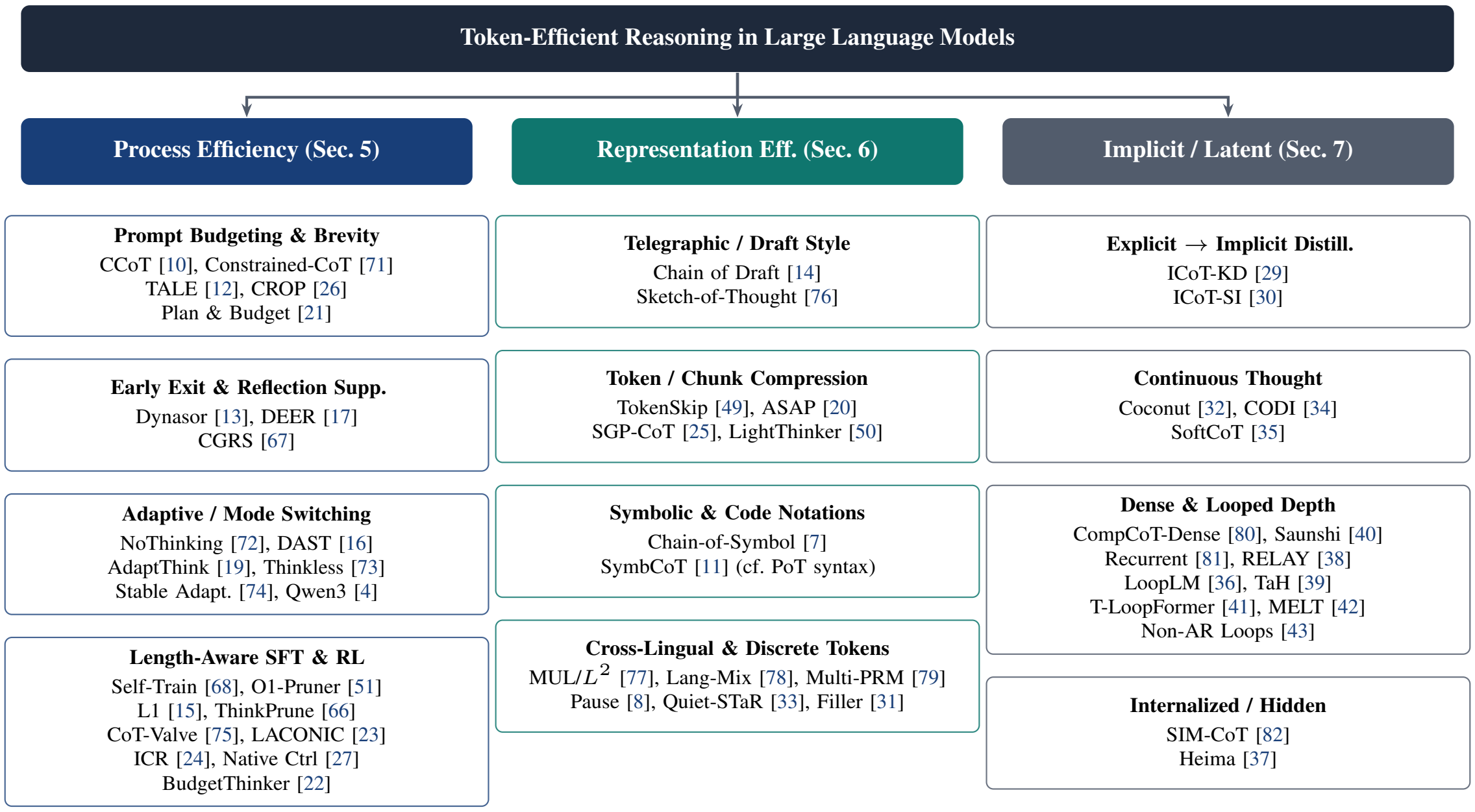

Explicit methods fall along two distinct dimensions: \textbf{reasoning process efficiency} (controlling how much explicit thinking occurs) and \textbf{reasoning representation efficiency} (optimizing in what medium thinking is expressed). A third pillar, \textbf{implicit and latent reasoning}, moves intermediate steps into hidden states (Section~\ref{sec:latent}). Figure~\ref{fig:taxonomy} summarizes this taxonomy across all three pillars.

% ============================================================
% Section 5: Reasoning Process Efficiency
% ============================================================
\section{Optimizing Reasoning Process Efficiency}
\label{sec:process}

Methods in this section preserve human-readable natural language as the reasoning medium while reducing how much explicit thinking occurs.

\subsection{Prompt-Guided Brevity and Token Budgeting}
Static prompting is the simplest lever for shortening traces. \textbf{Concise CoT (CCoT)}~\cite{renze2024concise} instructs models to produce concise step-by-step rationales, cutting average token cost by 22.67\% across mixed QA tasks, though GPT-3.5 loses 27.69\% accuracy on math \cite{renze2024concise}. \textbf{Constrained-CoT}~\cite{nayab2024ccot} evaluates explicit word- and token-budget instructions embedded in prompts, showing that tightening caps cuts cost substantially on straightforward tasks while amplifying accuracy drops once budgets fall below the steps needed for multi-step arithmetic. Instead of a fixed cap, \textbf{TALE}~\cite{han2024tale} estimates a per-problem token budget before solving and embeds that target directly into the prompt. \textbf{CROP}~\cite{shah2026crop} applies regularized prompt optimization to elicit concise traces in black-box deployment pipelines without weight updates, cutting output tokens by 74.8\% on GSM8K, 80.6\% on Object Counting, and 66.5\% on LogiQA while retaining comparable accuracy on Gemini 2.0 Flash. To handle varying step complexity within a single problem, \textbf{Plan and Budget}~\cite{lin2026planbudget} decomposes queries into sub-questions, weights them by estimated difficulty, and allocates decaying token budgets adaptively within a single trajectory, mitigating both overthinking on easy steps and underthinking on harder ones. Prompt-based caps require no weight updates and are straightforward to apply to closed APIs, though smaller models often ignore numeric limits or cut out needed arithmetic steps \cite{xu2025cod,munkhbat2025selftrain}.

\subsection{Dynamic Early Exit and Reflection Suppression}
When post-solution overthinking dominates, decoding-time interventions exploit early answer emergence by probing intermediate reasoning states and stopping or curbing reflection once certainty saturates. \textbf{Dynasor}~\cite{fu2024dynasor} introduces Probe-In-The-Middle with a \emph{Certaindex} metric assessing answer consistency across intervals while discarding responses containing hesitation markers, cutting MATH-500 tokens by up to 29\% without hurting baseline accuracy and trimming DeepSeek-R1 tokens by 12\% on AIME and 24\% on AMC without retraining. \textbf{DEER} (Dynamic Early Exit in Reasoning)~\cite{fu2025deer} places checkpoints directly at action-transition tokens such as ``Wait'' or ``Alternatively'', induces a trial boxed answer, and terminates generation once mean or geometric-mean token confidence $\kappa$ exceeds a threshold $\lambda_{\mathrm{exit}}$. Evaluated across 10 benchmarks and 11 models ranging from 1.5B to 671B parameters, DEER cuts average generation length on programming benchmarks by 64.9\% with a $+2.1$ pass@1 gain and on BigCodeBench by 67.1\% with a $-0.2$ pass@1 change, lowering end-to-end latency by 27.9\% to 40.1\%, and up to 58.6\% with branch-parallel decoding \cite{fu2025deer}.

\textbf{CGRS} (Certainty-Guided Reflection Suppression)~\cite{cgrs2025} computes an entropy-based certainty score at reasoning checkpoints,
\begin{equation}
\gamma_{\mathrm{cert}} = 1 - \frac{1}{n\ln|\mathcal{V}|}\sum_{i=1}^{n} H(p_{a_i}),
\label{eq:cgrs}
\end{equation}
where $a$ is the probed tentative answer of length $n$, $\mathcal{V}$ is the vocabulary, and $H(p_{a_i}) = -p_{a_i}^\top \ln p_{a_i}$ denotes token entropy. Whenever $\gamma_{\mathrm{cert}} > \delta$, CGRS stochastically suppresses logits of reflection triggers.

These probes treat a certainty spike as evidence that remaining reflection steps are jointly redundant under Eq.~\eqref{eq:cf_redundancy}, an assumption that works well on structured code and routine math but can halt overconfident errors early. Placing checkpoints on lexical triggers such as ``Wait'' also ties decoding-time exit to model-specific phrasing \cite{fu2025deer}.

\subsection{Difficulty-Adaptive Reasoning, Mode Switching, and Thinking-Free Inference}
Adaptive methods decide whether explicit deliberation should fire at all. \textbf{NoThinking}~\cite{ma2025nothinking} bypasses deliberation by injecting an empty \texttt{<think></think>} thinking block, showing that on simpler Level-1 MATH-500 instances LRMs rival or outperform explicit thinking at a fraction of the tokens. With reference-free SimPO \cite{meng2024simpo}, \textbf{DAST} (Difficulty-Adaptive Slow-Thinking)~\cite{shen2025dast} introduces a \emph{token length budget} (TLB) difficulty proxy to align response length with intrinsic problem hardness. On MATH-500, DAST trims DeepSeek-R1-Distill-Qwen-7B down to 2,802 tokens from 3,506 (a 20.1\% drop) while accuracy shifts slightly from 92.8\% to 92.6\%. Hard-task fragility, however, persists. On AIME24, the same 7B DAST checkpoint falls from 60.0\% to 53.3\%, a loss of 6.7 percentage points. Because the paper reports $>30\%$ token savings as a cross-benchmark average rather than a matched AIME24-only figure, we exclude AIME24 from the scatter plot in Figure~\ref{fig:l1_scatter} and keep only the matched MATH-500 point. This gap shows that length regularization tuned on mixed distributions can penalize deep Olympiad-level derivations \cite{shen2025dast}.

For end-to-end RL mode selection, \textbf{AdaptThink}~\cite{zhang2025adaptthink} frames NoThinking-versus-Thinking switching as constrained RL optimization with importance sampling to prevent collapse into exclusively long thinking, reducing length by up to 53\% while lifting accuracy by up to 2.4 percentage points on DeepSeek-R1-Distill-Qwen-1.5B across GSM8K, MATH-500, and AIME24. \textbf{Thinkless}~\cite{fang2025thinkless} introduces two control tokens, \texttt{<short>} and \texttt{<think>}, trained via Decoupled GRPO (DeGRPO), separating the mode-selection token loss from the response accuracy loss to avoid collapse. Across Minerva Algebra, MATH-500, and GSM8K, it reduces long-chain thinking invocation by 50\%--90\%. At the foundation-model level, \textbf{Qwen3}~\cite{qwen2025qwen3} natively integrates hybrid thinking and non-thinking modes inside a unified model family. More recently, Xu et al.~\cite{xu2026stableadaptive} stabilize end-to-end adaptive thinking by combining hybrid fine-tuning warm-up with GRPO advantage shaping and length-aware gradient regulation, mitigating the mode collapse observed when mixing long-thinking and direct-answer trajectories.

Mode-switching methods are most useful on mixed-difficulty traffic where easy prompts need little or no deliberation. Reported figures across this family are also hard to line up: AdaptThink gives upper-bound gains on a 1.5B model, Thinkless reports thinking-invocation rates, and DAST reveals sensitivity on Olympiad-level problems when difficulty estimates drift.

\subsection{Training-Based Length Control and Optimization Objectives}
Supervised and RL-based methods internalize concise reasoning directly into model weights. Munkhbat et al.~\cite{munkhbat2025selftrain} show that rejection-sampled self-training on naturally concise correct traces reliably shortens outputs across diverse LLMs, though naive shortest-path SFT degrades hard-task accuracy \cite{shen2025dast}. \textbf{O1-Pruner}~\cite{luo2025o1pruner} replaces raw filtering with \emph{length-harmonizing fine-tuning}, an RL-style objective rewarding shorter trajectories relative to reference baselines while penalizing accuracy drops. \textbf{Kimi k1.5}~\cite{kimi2025k15} combines long2short RL length penalties with model merging and rejection sampling to transfer long-CoT reasoning into more concise inference behavior.

For fine-grained runtime budget control, \textbf{L1}~\cite{aggarwal2025l1} introduces Length Controlled Policy Optimization (\textbf{LCPO}) with two reward formulations:
\begin{align}
r_{\mathrm{Exact}}(y, y^*, n^*) &= \mathbb{I}(y = y^*) - \alpha_{\mathrm{L}} \, |n^* - n_y|, \label{eq:lcpo_exact} \\
r_{\mathrm{Max}}(y, y^*, n^*) &= \mathbb{I}(y = y^*) \cdot \mathrm{clip}\bigl(\alpha_{\mathrm{L}}(n^* - n_y) + \delta_{\mathrm{L}},\, 0,\, 1\bigr), \label{eq:lcpo_max}
\end{align}
where $y^*$ is the gold answer, $n^*$ is the requested budget, $n_y$ is the generated length, and $\alpha_{\mathrm{L}} > 0, \delta_{\mathrm{L}}$ balance length adherence against binary correctness $\mathbb{I}(y=y^*)$. In practice, $\alpha_{\mathrm{L}}$ is tuned to match the scale of the token budget $n^*$ so that length deviations do not overwhelm the $\{0,1\}$ accuracy signal, while setting $\delta_{\mathrm{L}} = 0.5$ prefers slightly over-budget correct answers over wrong ones. \textbf{L1-Exact} can pad trivially easy problems to match $n^*$, whereas \textbf{L1-Max} flexibly stays under a ceiling with an average 1.3\% soft violation rate, outperforming heuristic budget-forcing baselines such as \textbf{s1}~\cite{muennighoff2025s1} across token ranges. Instead of soft reward shaping, \textbf{LACONIC}~\cite{liu2026laconic} introduces a primal-dual clipped-cost GRPO objective with a capped Lagrange multiplier that enforces average token budgets directly. It preserves out-of-domain accuracy on general knowledge and multilingual tasks with 44\% fewer tokens while outperforming L1 and ThinkPrune baselines. Via online budget signaling, \textbf{BudgetThinker}~\cite{wen2026budgetthinker} inserts periodic special control tokens conveying the remaining reasoning-budget ratio inside a two-stage SFT and curriculum RL pipeline. Relative to no-control-token RL, budget-ratio signaling raises accuracy by 3.2, 4.0, and 4.6 points at 1K, 2K, and 10K budgets respectively and transfers cleanly to controlled code-domain experiments.

Three other approaches target length through hard caps, unbiased policy gradients, or continuous parameter control. \textbf{ThinkPrune}~\cite{hou2025thinkprune} enforces explicit maximum generation caps during GRPO training (either one-shot at 2K, 3K, or 4K tokens or iteratively across rounds), cutting length by up to 50\% on DeepSeek-R1-Distill-Qwen-1.5B under a 10\% relative AIME accuracy-drop tolerance. \textbf{Dr.\ GRPO}~\cite{liu2025drgrpo} removes GRPO's length-normalization bias on wrong responses. \textbf{CoT-Valve}~\cite{ma2025cotvalve} learns a low-rank parameter direction that smoothly compresses QwQ-32B-Preview on GSM8K down to 225 tokens from 741 (nearly a 70\% cut, shifting accuracy from 95.07\% to 94.92\%), and on the 30-problem AIME benchmark shrinks traces from 6,827 to 4,629 tokens ($-32.2\%$, $-3.33$~pp, one additional error). Across both text-only LLMs and multimodal models, Huang et al.~\cite{huang2026nativecontrol} introduce a rollout strategy that improves AIME24/25 accuracy by an average of 1.7 percentage points over existing RL baselines while generating fewer tokens.

In Eqs.~\eqref{eq:budget}--\eqref{eq:perf}, LCPO's fixed penalty $\alpha_{\mathrm{L}}$ acts as a hand-tuned shadow price, whereas LACONIC learns the dual multiplier for an expected budget $B$. Exact-length objectives such as L1-Exact can pad trivial inputs to hit $n^*$, while hard-cap methods like ThinkPrune enforce strict ceilings at higher risk on long derivations. CoT-Valve avoids retraining across budgets, though on the 30-problem AIME set a single error shifts accuracy by 3.33 percentage points.

\subsection{Mitigating Underthinking Without Inducing Verbosity}
Aggressive length pruning exposes premature termination as an opposing risk to overthinking. \textbf{Thought Switching Penalty (Tip)}~\cite{wang2025underthinking} addresses this at decoding time without retraining by down-weighting logits of thought-transition tokens such as ``alternatively'', encouraging LRMs to follow promising initial lines of thought to completion before switching. Empirically, Su et al.~\cite{su2025between} show that models tend to overthink easy questions and underthink harder problems that exceed perceived difficulty, noting that on MATH incorrect traces frequently average over 6,000 tokens versus under 3,000 for correct ones. \textbf{OptimalThinkingBench}~\cite{aggarwal2025optimalthinking} jointly evaluates both overthinking and underthinking within a single benchmark and finds that existing optimization methods often improve one sub-benchmark at the expense of the other. Wang et al.~\cite{wang2026icr} trace this shift to RL optimization, arguing that explicit length penalties exploit easy shortening directions as accuracy--length correlation weakens during training and push policies into underthinking. Their \emph{Implicit Compression Regularization (ICR)} instead leverages internal shorter rollout distributions fully on-policy, avoiding explicit length penalties and extra training cost while preserving accuracy--length correlation and improving the Pareto frontier.

% ============================================================
% Section 6: Compact and Unreadable Reasoning Representations
% ============================================================
\section{Compact and Unreadable Reasoning Representations}
\label{sec:unreadable}

Natural language evolved for human communication, favoring fluency and redundancy over token-level density inside autoregressive Transformers. This section examines methods that modify the explicit discrete medium itself.

\subsection{Telegraphic and Draft-Style Explicit Compression}
\textbf{Chain of Draft (CoD)}~\cite{xu2025cod} uses few-shot exemplars to elicit terse notes of roughly five words per step. On GSM8K, GPT-4o trims outputs by 78.6\% (205.1 down to 43.9 tokens), though accuracy dips from 95.4\% to 91.1\%. On sports understanding, traces shrink to 14.3 tokens from 189.4, just 7.6\% of standard CoT \cite{xu2025cod}. Zero-shot CoD without draft examples degrades substantially, falling to 84.4\% on GPT-4o and 65.5\% on Claude 3.5 Sonnet on GSM8K, and smaller models with at most 3B parameters exhibit wider gaps relative to standard CoT. \textbf{Sketch-of-Thought (SoT)}~\cite{aytes2025sot} extends drafting with adaptive cognitive sketching templates across 18 reasoning datasets spanning multiple languages and modalities, cutting tokens by up to 84\% with minimal accuracy loss.

\subsection{Token-Level Pruning and In-Context Chunk Compression}
\textbf{TokenSkip}~\cite{xia2025tokenskip} estimates token-level importance inside explicit CoT sequences, strips low-utility tokens to create compressed training targets at controllable ratios, and fine-tunes models to generate shorter chains directly. On Qwen2.5-14B-Instruct evaluated on GSM8K, TokenSkip trims average reasoning length by 42.2\% (313 down to 181 tokens) while keeping accuracy within 0.4 percentage points. \textbf{LightThinker}~\cite{zhang2025lightthinker} targets both output length and KV-cache growth by compressing completed intermediate thoughts into compact gist representations and discarding raw verbose text mid-stream, which directly lowers the reasoning term $T_{\mathrm{reasoning}}$ in Eq.~\eqref{eq:token_decomp}. Unlike flat importance scoring, \textbf{ASAP}~\cite{zeng2025asap} applies coarse-to-fine anchor-guided pruning based on first-token surprisal for efficient code reasoning. On LiveCodeBench v4/v5 \cite{jain2025livecodebench}, ASAP lowers token generation by 23.5\% and inference latency by 43.5\% at 36.19\% pass@1. At the level of semantic units, \textbf{SGP-CoT}~\cite{ma2026sgpcot} scores each reasoning unit using internal answer-impact and coherence-impact likelihoods to construct targeted pruning preference pairs without external annotators, cutting both token count and wall-clock latency while maintaining stable accuracy. Because TokenSkip, ASAP, and SGP-CoT score tokens or units independently before pruning multiple spans at once, aggressive compression can trigger the non-additivity gap in Eq.~\eqref{eq:cf_redundancy} by removing several low-salience tokens that jointly anchor a later step.

\subsection{Symbolic, Structured, and Code-Style Notations}
Formal symbols, structured expressions, and pseudocode encode multi-step state updates far more compactly than narrative prose. \textbf{Chain-of-Symbol (CoS)}~\cite{hu2023cos} replaces natural-language descriptions of spatial and planning environments with condensed symbolic tokens, cutting token counts while improving planning accuracy. \textbf{SymbCoT}~\cite{xu2024symbcot} embeds formal logical expressions and deduction rules directly inside CoT traces, improving fidelity and structured conciseness on formal logic benchmarks. As a related conceptual reference, \textbf{Program of Thoughts (PoT)}~\cite{chen2023pot} separates semantic planning from numerical computation via concise code statements. Although canonical PoT delegates execution to an external Python interpreter, its syntax shows why structured variable assignments compress state tracking better than free-form English inside Transformer attention patterns.

\subsection{Mixed-Language and Cross-Lingual Efficient Reasoning}
Subword tokenizers segment identical semantic concepts into markedly different token counts across languages. Empirical analysis across AIME, GPQA, and MATH-500 shows that multilingual LRMs engage in spontaneous code-switching mid-reasoning and exhibit substantial cross-lingual variance in output length \cite{chen2025multilingual}. Exploiting this asymmetry, \textbf{Multilingual Unification Learning} (MUL/$L^2$)~\cite{chen2025multilingual} trains on step-wise multilingual reasoning annotations spanning diverse language families, reducing inference token usage and improving generalization even when decoding in a single target language. Wang et al.~\cite{wang2025multilingualprm} similarly examine multilingual CoT inside Process Reward Model (PRM) training, highlighting how step-level verification quality and reasoning verbosity diverge across languages and motivating language-aware supervision when mixing scripts. In addition, Son et al.~\cite{son2025langmixed} show that Language-Mixed CoT consistently outperforms monolingual CoT across mid-resource reasoning benchmarks, balancing reasoning accuracy against cultural and lexical efficiency.

\subsection{Learned Discrete Tokens, Pause Tokens, and Hidden Computation}
Some methods emit placeholder tokens that carry no human-readable meaning and serve only as extra computation steps. \textbf{Pause Tokens}~\cite{goyal2024pause} insert learnable \texttt{<pause>} tokens prior to answering during pretraining and fine-tuning, granting extra sequential Transformer operations that yield gains of $+18$ exact-match points on SQuAD, $+8\%$ on CommonSenseQA, and $+1\%$ on GSM8K at the 1B scale. \textbf{Quiet-STaR}~\cite{zelikman2024quietstar} generalizes hidden rationale generation to every token position in general text via REINFORCE, teaching language models to think briefly before predicting future tokens without task-specific CoT labels. \textbf{Filler Tokens} (\emph{Dot by Dot}~\cite{pfau2024filler}) go even further: meaningless repeated tokens such as ``\texttt{. . .}'' enable Transformers to solve algorithmic tasks like 3SUM that fail without intermediate positions, showing that discrete tokens can separate computation from natural-language prose.

% ============================================================
% Section 7: Implicit and Latent Reasoning (Dedicated Chapter)
% ============================================================
\section{Implicit and Latent Reasoning}
\label{sec:latent}

Implicit and latent reasoning bypasses explicit vocabulary emission altogether, iterating inside continuous hidden states. As noted in Section~2.1, evaluation here tracks explicit tokens together with latent depth ($k$ or $r$), extra modules, FLOPs, and latency.

\subsection{Explicit-to-Implicit Internalization}
\textbf{ICoT-KD}~\cite{deng2023icotkd} introduced implicit CoT via knowledge distillation, using an auxiliary emulator module to align student hidden states with an explicit teacher. \textbf{ICoT-SI} (Stepwise Internalization)~\cite{deng2024implicit} removes this emulator overhead by progressively stripping left-side CoT tokens from training targets across curriculum stages until no explicit intermediate tokens remain. On GPT-2 Small, ICoT-SI solves up to $9\times 9$ multiplication, whereas ICoT-KD fails at $5\times 5$, and on Mistral-7B it surpasses 50\% accuracy on GSM8K with zero explicit intermediate tokens, exceeding GPT-4's 44\% direct-answering baseline while matching No-CoT inference speed \cite{deng2024implicit}.

\subsection{Continuous Thought and Soft Reasoning}
Continuous-thought architectures keep intermediate steps inside hidden space by feeding latent vectors directly back as input embeddings. \textbf{Coconut}~\cite{hao2024coconut} passes the last-layer hidden state as the next input embedding under an ICoT-inspired curriculum. Because continuous thoughts need not commit to a single discrete token at branching points, they encode superposed candidate paths (akin to latent breadth-first search) and outperform explicit CoT on search-heavy logical planning tasks such as ProntoQA and ProsQA with fewer emitted tokens. \textbf{CODI}~\cite{shen2025codi} streamlines Coconut's multi-stage schedule by training a shared model with single-stage self-distillation, jointly optimizing an explicit CoT teacher task and an implicit continuous student task aligned at key activations:
\begin{equation}
\mathcal{L}_{\mathrm{CODI}} = \alpha_{\mathrm{C}}\mathcal{L}_{\mathrm{student}} + \beta_{\mathrm{C}}\mathcal{L}_{\mathrm{KD}} + \gamma_{\mathrm{C}}\mathcal{L}_{\mathrm{teacher}},
\label{eq:codi}
\end{equation}
where $\alpha_{\mathrm{C}}, \beta_{\mathrm{C}}, \gamma_{\mathrm{C}}$ weight the student, activation-distillation, and teacher losses. \textbf{SoftCoT}~\cite{xu2025softcot} instead generates soft continuous thought tokens from a frozen lightweight assistant model projected into the target LLM's embedding space, while \textbf{CompCoT-Dense}~\cite{cheng2024ccot}, distinct from explicit Concise CoT, compresses reasoning chains into a controllable number of dense ``contemplation tokens,'' allowing users to adjust test-time latent compute smoothly without emitting verbose natural language. \textbf{SIM-CoT}~\cite{wei2025simcot} stabilizes continuous-latent training via step-level supervised alignment to guide continuous latent states directly. In multimodal reasoning, \textbf{Heima}~\cite{shen2025heima} compresses intermediate rationales into compact latent tokens while preserving fidelity under sufficient mutual information, as further discussed in Section~8.4.

\subsection{Recurrent Depth and Looped Transformers}
Looped and recurrent-depth Transformers separate test-time compute depth from both parameter count and emitted sequence length, enabling multi-step latent computation without generating verbose intermediate text. From a theoretical perspective, Saunshi et al.~\cite{saunshi2025looped} demonstrate that many reasoning problems require substantial effective depth rather than large parameter counts; looped models exhibit scaling behavior analogous to inference-time CoT scaling while exposing a sharp gap between reasoning and memorization. Geiping et al.~\cite{geiping2025recurrent} iterate a shared Transformer core block in latent space prior to decoding. At 3.5B parameters trained on 800B tokens, varying the number of silent iterations $r$ smoothly scales performance up to a compute envelope equivalent to roughly 50B parameters without emitting extra reasoning tokens \cite{geiping2025recurrent}. In contrast to purely silent recurrence, \textbf{RELAY}~\cite{yu2025relay} aligns looped Transformer iterations directly with explicit CoT steps, exploiting the stronger length generalization of parameter-shared loops to produce higher-quality reasoning supervision for standard autoregressive models. \textbf{LoopLM}~\cite{zhu2025looplm} trains looped models (the Ouro family) with an entropy-regularized gating objective for learned early exit, reporting reasoning traces better aligned with final outputs than explicit CoT.

Applying the same number of loops to every token creates a latent form of overthinking, since trivial syntax or suffix tokens stabilize after one pass, so extra iterations waste FLOPs and can even flip predictions. Both \textbf{Think-at-Hard (TaH)}~\cite{fu2025tah} and \textbf{T-LoopFormer}~\cite{yu2026tloopformer} route compute selectively instead. TaH pairs duo-causal attention with a learned decider on Qwen3-Base (0.6B/1.7B), lifting average accuracy by 3.0\% and 3.8\% over single-iteration baselines and beating Ouro by 3.8\%--4.4\% with 93\% fewer iterations across math, QA, and code. T-LoopFormer achieves elastic depth through a lightweight token-choice router and a recursion-wise KV cache, letting solved tokens exit early; its average recurrent depth is 3.69 with a long tail. Memory creates a separate bottleneck because appending KV states on every loop multiplies cache footprint by the loop count. \textbf{MELT}~\cite{vendrell2026melt} avoids this by sharing one gated KV cache per layer across loops, cutting memory roughly $4\times$ relative to Ouro at matched AIME26 accuracy after lightweight distillation. Rather than iterating serially, Grau Garc\'{i}a et al.~\cite{garcia2026loops} refine latent slots in parallel before decoding answers autoregressively; on an H100 GPU this runs faster than reasoning SFT (11.47~s vs.\ 15.16~s) though at higher peak memory (6.3~GiB vs.\ 3.3~GiB).

\subsection{Compute-Efficiency Analysis}
Silent reasoning is not free. Each continuous-thought step $k$ or recurrent loop $r$ still executes a full Transformer forward pass whose FLOPs mirror explicit token decoding. In terms of Eqs.~\eqref{eq:budget}--\eqref{eq:perf}, setting $C(x,\pi) = T_{\mathrm{output}}$ therefore breaks the Pareto trade-off once computation moves into hidden states. True FLOPs and latency reductions occur only when intermediate steps are absorbed into feed-forward weights with zero extra passes, as in ICoT-SI \cite{deng2024implicit}, or when latent superposition shrinks the required step count substantially below explicit backtracking length so that $k \ll T_{\mathrm{explicit}}$. Moreover, findings on latent overthinking show that uniform looping wastes FLOPs and can flip already-correct predictions on easy tokens, making token-selective routing essential \cite{fu2025tah,yu2026tloopformer}, while KV-cache replication across loops introduces a secondary memory bottleneck alongside compute cost \cite{vendrell2026melt}.

Overall, latent and looped methods currently offer stronger parameter efficiency and branching flexibility than explicit CoT, but headline token savings are frequently overstated relative to wall-clock cost. Until studies report matched FLOPs, peak memory, and end-to-end latency alongside strong explicit baselines (Table~\ref{tab:latent_audit}), their practical advantage over length-controlled explicit policies remains unproven on general reasoning workloads. Table~\ref{tab:latent_audit} summarizes the structural compute properties of major implicit paradigms.

\begin{table}[!htbp]
\centering
\scriptsize
\setlength{\tabcolsep}{4.2pt}
\caption{Structural compute- and memory-efficiency comparison of all 15 implicit and latent reasoning methods in Table~\ref{tab:method_matrix}. Min Exp.\ Tok.\ denotes minimal explicit tokens and Extra Mod.\ denotes extra modules: \cmark\ marks a separate auxiliary model, \pmark\ a lightweight learned module or gate, and \xmark\ none. For FLOPs and KV-Cache, \cmark\ denotes zero extra pass or depth-independent memory, \pmark\ conditional savings when $k \ll T_{\mathrm{explicit}}$ or compressed caching, and \xmark\ per-loop overhead. Quantitative FLOPs and latency ratios are omitted due to inconsistent reporting across studies.}
\label{tab:latent_audit}
\begin{tabular}{lccccc}
\toprule
\textbf{Method} & \textbf{Min Exp.\ Tok.} & \textbf{Extra Mod.} & \textbf{Dyn.\ Depth} & \textbf{FLOPs vs.\ CoT} & \textbf{KV-Cache / Mem.} \\
\midrule
ICoT-KD \cite{deng2023icotkd} & \cmark & \cmark~(emulator) & \xmark & \pmark & \cmark~(std.\ KV) \\
ICoT-SI \cite{deng2024implicit} & \cmark & \xmark & \xmark & \cmark~(0 extra) & \cmark~(std.\ KV) \\
Coconut \cite{hao2024coconut} & \cmark & \xmark & \xmark~(fixed $k$) & \pmark & \pmark~(latent KV) \\
CODI \cite{shen2025codi} & \cmark & \xmark~(shared) & \xmark~(fixed $k$) & \pmark & \pmark~(latent KV) \\
SoftCoT \cite{xu2025softcot} & \cmark & \cmark~(assistant) & \xmark & \pmark & \pmark~(soft KV) \\
CompCoT-Dense \cite{cheng2024ccot} & \cmark & \xmark & \pmark~(tunable $k$) & \pmark & \pmark~(dense KV) \\
SIM-CoT \cite{wei2025simcot} & \cmark & \xmark & \xmark~(fixed $k$) & \pmark & \pmark~(latent KV) \\
Recurrent \cite{geiping2025recurrent} & \cmark & \xmark~(core loop) & \cmark~(tunable $r$) & \pmark & \xmark~(per-loop KV) \\
RELAY \cite{yu2025relay} & \cmark & \xmark~(loop align) & \pmark~(aligned $r$) & \pmark & \xmark~(per-loop KV) \\
LoopLM \cite{zhu2025looplm} & \cmark & \pmark~(gating) & \cmark~(early exit) & \pmark & \xmark~(per-loop KV) \\
TaH \cite{fu2025tah} & \cmark & \pmark~(decider) & \cmark~(per-token $r$) & \pmark & \pmark~(selective $r$) \\
T-LoopFormer \cite{yu2026tloopformer} & \cmark & \pmark~(router) & \cmark~(elastic $r$) & \pmark & \pmark~(rec.-wise KV) \\
MELT \cite{vendrell2026melt} & \cmark & \pmark~(gated KV) & \pmark~(loop share) & \pmark & \cmark~(shared KV) \\
Non-AR Loops \cite{garcia2026loops} & \cmark & \pmark~(slots) & \pmark~(parallel $r$) & \pmark & \xmark~(slot workspace) \\
Heima \cite{shen2025heima} & \cmark & \xmark~(hidden) & \xmark~(fixed $k$) & \pmark & \pmark~(compressed KV) \\
\bottomrule
\end{tabular}
\end{table}

% ============================================================
% Section 8: Evaluation, Synthesis, and Methodological Caveats
% ============================================================
\section{Evaluation, Empirical Overview, and Cross-Modal Extension}
\label{sec:eval}

\subsection{Efficiency Metrics}
Accuracy and total output tokens $T_{\mathrm{output}}$ capture only coarse trade-offs, so recent work relies on several specialized metrics. Outcome Efficiency and Process Efficiency~\cite{chen2024overthinking} separate the fraction of tokens preceding the first correct answer from the non-redundancy of subsequent attempts. The Underthinking Score $\xi_{\mathrm{UT}}$~\cite{wang2025underthinking}, defined in Eq.~\eqref{eq:underthinking}, evaluates token utility specifically on incorrect responses. Reasoning Verbosity and CoT Trigger Rate~\cite{zhu2025concise} quantify conciseness and how often production queries invoke long thinking blocks. Finally, the asymmetric Accuracy--Efficiency Score (AES)~\cite{luo2025o1pruner} penalizes accuracy loss more severely than equivalent gains using $\alpha_{\mathrm{A}}=1$, $\beta_{\mathrm{A}}=3$, and $\gamma_{\mathrm{A}}=5$:
\begin{equation}
\mathrm{AES} = \begin{cases}
\alpha_{\mathrm{A}} \Delta L + \beta_{\mathrm{A}} |\Delta A|, & \Delta A \ge 0, \\
\alpha_{\mathrm{A}} \Delta L - \gamma_{\mathrm{A}} |\Delta A|, & \Delta A < 0,
\end{cases}
\label{eq:aes}
\end{equation}
where $\Delta L = (L_{\mathrm{base}}-L)/L_{\mathrm{base}}$ and $\Delta A = (A-A_{\mathrm{base}})/A_{\mathrm{base}}$ are relative fractional changes, whereas Figure~\ref{fig:l1_scatter} plots absolute accuracy shifts in percentage points for direct comparability across heterogeneous baseline levels. Because $\Delta A$ normalizes by $A_{\mathrm{base}}$, AES can amplify small absolute swings on low-baseline competition benchmarks.

\subsection{Reported Empirical Trade-offs}
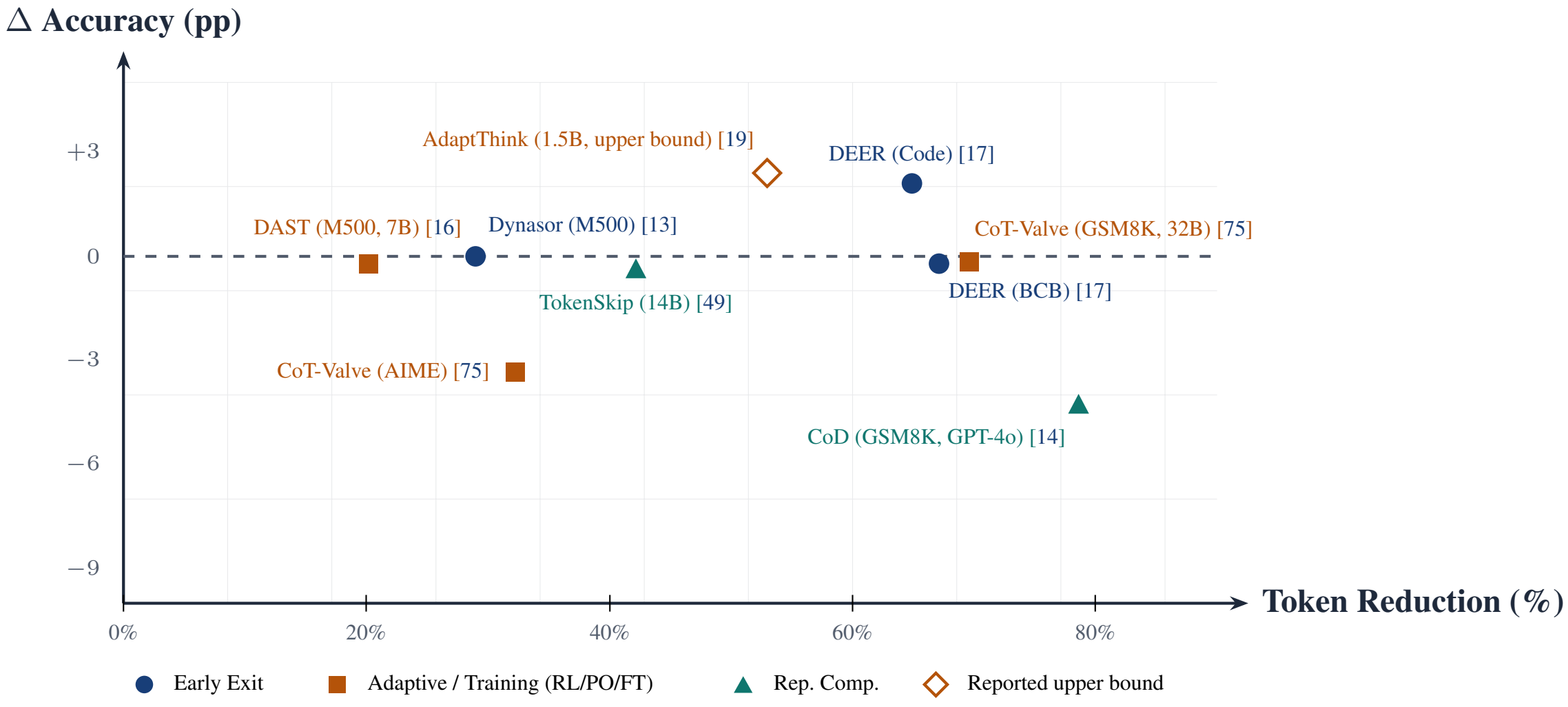
\begin{figure}[tbp]
\centering
\begin{tikzpicture}[scale=1.0]
  % Axes: x = Token Reduction % (0 to 90), y = Delta Accuracy pp (-5 to +4)
  \draw[step=1, softgray!90!gray, very thin] (0,0) grid (10.5,5.0);
  \draw[-{Stealth[length=5pt]}, thick, ink] (0,0) -- (10.8,0) node[right, font=\footnotesize\bfseries]{Token Reduction (\%)};
  \draw[-{Stealth[length=5pt]}, thick, ink] (0,0) -- (0,5.3) node[above, font=\footnotesize\bfseries]{$\Delta$ Accuracy (pp)};

  % Horizontal zero-loss line (y=3.33 corresponds to 0 pp; scale: 1 unit = 3 pp, offset 0 pp at y=3.33 -> range -10 to +5)
  \draw[dashed, slate, thick] (0,3.33) -- (10.5,3.33);
  \node[font=\tiny, text=slate, anchor=east] at (-0.1,3.33) {$0$};
  \node[font=\tiny, text=slate, anchor=east] at (-0.1,4.33) {$+3$};
  \node[font=\tiny, text=slate, anchor=east] at (-0.1,2.33) {$-3$};
  \node[font=\tiny, text=slate, anchor=east] at (-0.1,1.33) {$-6$};
  \node[font=\tiny, text=slate, anchor=east] at (-0.1,0.33) {$-9$};

  % X ticks: 0 to 90% -> 10.5 units => 10% = 1.167 units
  \foreach \pct/\x in {0/0, 20/2.33, 40/4.67, 60/7.0, 80/9.33}
    \draw (\x,0.08) -- (\x,-0.08) node[below, font=\tiny, text=slate]{\pct\%};

  % Points (x = pct * 10.5 / 90, y = 3.33 + dAcc / 3)
  \fill[navy] (7.57, 4.03) circle (2.8pt);
  \node[font=\tiny, text=navy, above] at (7.57, 4.09) {DEER (Code) \cite{fu2025deer}};
  \fill[navy] (7.83, 3.26) circle (2.8pt);
  \node[font=\tiny, text=navy, below right] at (7.80, 3.20) {DEER (BCB) \cite{fu2025deer}};
  \fill[navy] (3.38, 3.33) circle (2.8pt);
  \node[font=\tiny, text=navy, above right] at (3.38, 3.40) {Dynasor (M500) \cite{fu2024dynasor}};
  \draw[amber, thick, fill=white] (6.18, 4.13+0.13) -- (6.18+0.13, 4.13) -- (6.18, 4.13-0.13) -- (6.18-0.13, 4.13) -- cycle;
  \node[font=\tiny, text=amber, above left] at (6.18, 4.22) {AdaptThink (1.5B, upper bound) \cite{zhang2025adaptthink}};
  \fill[amber] (2.35-0.09, 3.26-0.09) rectangle (2.35+0.09, 3.26+0.09);
  \node[font=\tiny, text=amber, above] at (2.25, 3.38) {DAST (M500, 7B) \cite{shen2025dast}};
  \fill[amber] (8.12-0.09, 3.28-0.09) rectangle (8.12+0.09, 3.28+0.09);
  \node[font=\tiny, text=amber, above right] at (8.05, 3.37) {CoT-Valve (GSM8K, 32B) \cite{ma2025cotvalve}};
  \fill[amber] (3.76-0.09, 2.22-0.09) rectangle (3.76+0.09, 2.22+0.09);
  \node[font=\tiny, text=amber, left] at (3.64, 2.22) {CoT-Valve (AIME) \cite{ma2025cotvalve}};
  \fill[teal] (4.92, 3.31) -- (4.82, 3.12) -- (5.02, 3.12) -- cycle;
  \node[font=\tiny, text=teal, below] at (4.92, 3.09) {TokenSkip (14B) \cite{xia2025tokenskip}};
  \fill[teal] (9.17, 2.01) -- (9.07, 1.82) -- (9.27, 1.82) -- cycle;
  \node[font=\tiny, text=teal, below left] at (9.17, 1.80) {CoD (GSM8K, GPT-4o) \cite{xu2025cod}};
  \fill[navy] (0.20, -0.78) circle (2.4pt); \node[font=\tiny, right] at (0.36, -0.78) {Early Exit};
  \fill[amber] (2.05-0.08, -0.78-0.08) rectangle (2.05+0.08, -0.78+0.08); \node[font=\tiny, right] at (2.22, -0.78) {Adaptive / Training (RL/PO/FT)};
  \fill[teal] (5.95, -0.70) -- (5.86, -0.86) -- (6.04, -0.86) -- cycle; \node[font=\tiny, right] at (6.12, -0.78) {Rep.\ Comp.};
  \draw[amber, thick, fill=white] (7.80, -0.78+0.11) -- (7.80+0.11, -0.78) -- (7.80, -0.78-0.11) -- (7.80-0.11, -0.78) -- cycle; \node[font=\tiny, right] at (7.98, -0.78) {Reported upper bound};
\end{tikzpicture}
\caption{Reported $\Delta$ accuracy (pp) versus token reduction (\%) relative to each paper's own baseline. Abbreviations: M500 = MATH-500, BCB = BigCodeBench. The hollow diamond marks AdaptThink's reported upper bound across GSM8K, M500, and AIME24; DAST's unmatched AIME24 pair is omitted (see Section~\ref{sec:process}).}
\label{fig:l1_scatter}
\end{figure}

To avoid misleading cross-paper rankings across different base models, prompts, and decoding setups, Figure~\ref{fig:l1_scatter} plots trade-off points directly as reported in each primary paper. Every plotted point reflects a relative change against its own paper's baseline rather than a unified benchmark leaderboard.

In addition to the points plotted in Figure~\ref{fig:l1_scatter}, Sketch-of-Thought~\cite{aytes2025sot} reports up to 84\% token reduction across 18 datasets with minimal loss or gains, CCoT~\cite{renze2024concise} in Section~\ref{sec:process} demonstrates strong broad-QA savings alongside severe math sensitivity, while ICoT-SI~\cite{deng2024implicit} in Section~\ref{sec:latent} shows that progressive internalization can surpass direct-answering baselines using zero explicit intermediate tokens. Training-free compression works best on structured or easy-to-medium tasks but weakens on Olympiad-level problems, whereas RL-based methods achieve better accuracy--length trade-offs at higher training cost.

\subsection{Method Feature Matrix}
Table~\ref{tab:method_matrix} compares structural properties across 43 representative optimization methods from Sections~\ref{sec:process}--\ref{sec:latent}, covering explicit process control, compressed representations, and implicit or latent architectures. Conceptual mechanisms, model releases, and auxiliary analyses shown in Figure~\ref{fig:taxonomy} (e.g., Qwen3 \cite{qwen2025qwen3}, Pause/Quiet-STaR/Filler \cite{goyal2024pause,zelikman2024quietstar,pfau2024filler}, Saunshi et al.~\cite{saunshi2025looped}, Multi-PRM \cite{wang2025multilingualprm}, Constrained-CoT \cite{nayab2024ccot}, Self-Train \cite{munkhbat2025selftrain}, MUL/$L^2$ \cite{chen2025multilingual}, and Language-Mixed CoT \cite{son2025langmixed}) are omitted from the matrix to keep the comparison focused on optimization methods, while classic baselines such as CCoT \cite{renze2024concise} and NoThinking \cite{ma2025nothinking} remain for reference.

\begin{table}[tbp]
\centering
\scriptsize
\renewcommand{\arraystretch}{0.82}
\setlength{\tabcolsep}{5pt}
\caption{Structural feature matrix across 43 representative optimization methods grouped as 20 Process (Sec.~5), 8 Representation (Sec.~6), and 15 Implicit/Latent (Sec.~7). Here \cmark\ denotes yes, \pmark\ partial or conditional support, and \xmark\ no. Years indicate first public release year for consistency across preprints and proceedings.}
\label{tab:method_matrix}
\begin{tabular}{lccccccc}
\toprule
\textbf{Method} & \textbf{Year} & \textbf{Train?} & \textbf{Adaptive} & \textbf{Math} & \textbf{Logic} & \textbf{Code} & \textbf{Tok.\ Tracks Compute*} \\
\midrule
\multicolumn{8}{l}{\textit{Process Efficiency (Sec.~5, 20 methods)}} \\
CCoT \cite{renze2024concise} & 2024 & \xmark & \xmark & \cmark & \pmark & \xmark & \cmark \\
TALE \cite{han2024tale} & 2024 & \xmark & \cmark & \cmark & \xmark & \xmark & \cmark \\
Plan \& Budget \cite{lin2026planbudget} & 2025 & \xmark & \cmark & \cmark & \pmark & \xmark & \cmark \\
CROP \cite{shah2026crop} & 2026 & \xmark & \pmark & \cmark & \cmark & \xmark & \cmark \\
Dynasor \cite{fu2024dynasor} & 2024 & \xmark & \cmark & \cmark & \xmark & \xmark & \cmark \\
DEER \cite{fu2025deer} & 2025 & \xmark & \cmark & \cmark & \pmark & \cmark & \cmark \\
CGRS \cite{cgrs2025} & 2025 & \xmark & \cmark & \cmark & \cmark & \xmark & \cmark \\
NoThinking \cite{ma2025nothinking} & 2025 & \xmark & \xmark & \cmark & \xmark & \cmark & \cmark \\
DAST \cite{shen2025dast} & 2025 & \cmark & \cmark & \cmark & \xmark & \xmark & \cmark \\
AdaptThink \cite{zhang2025adaptthink} & 2025 & \cmark & \cmark & \cmark & \pmark & \xmark & \cmark \\
Thinkless \cite{fang2025thinkless} & 2025 & \cmark & \cmark & \cmark & \xmark & \xmark & \cmark \\
Stable Adapt.\ \cite{xu2026stableadaptive} & 2026 & \cmark & \cmark & \cmark & \xmark & \xmark & \cmark \\
O1-Pruner \cite{luo2025o1pruner} & 2025 & \cmark & \pmark & \cmark & \xmark & \xmark & \cmark \\
L1 (LCPO) \cite{aggarwal2025l1} & 2025 & \cmark & \pmark & \cmark & \pmark & \xmark & \cmark \\
BudgetThinker \cite{wen2026budgetthinker} & 2025 & \cmark & \cmark & \cmark & \pmark & \cmark & \cmark \\
ThinkPrune \cite{hou2025thinkprune} & 2025 & \cmark & \pmark & \cmark & \xmark & \xmark & \cmark \\
LACONIC \cite{liu2026laconic} & 2026 & \cmark & \cmark & \cmark & \pmark & \xmark & \cmark \\
ICR \cite{wang2026icr} & 2026 & \cmark & \cmark & \cmark & \xmark & \xmark & \cmark \\
CoT-Valve \cite{ma2025cotvalve} & 2025 & \cmark & \pmark & \cmark & \xmark & \xmark & \cmark \\
Native Ctrl \cite{huang2026nativecontrol} & 2026 & \cmark & \cmark & \cmark & \xmark & \xmark & \cmark \\
\midrule
\multicolumn{8}{l}{\textit{Representation Efficiency (Sec.~6, 8 methods)}} \\
CoD \cite{xu2025cod} & 2025 & \xmark & \xmark & \cmark & \pmark & \xmark & \cmark \\
SoT \cite{aytes2025sot} & 2025 & \xmark & \cmark & \cmark & \cmark & \pmark & \cmark \\
TokenSkip \cite{xia2025tokenskip} & 2025 & \cmark & \pmark & \cmark & \xmark & \xmark & \cmark \\
ASAP \cite{zeng2025asap} & 2025 & \cmark & \cmark & \xmark & \xmark & \cmark & \cmark \\
SGP-CoT \cite{ma2026sgpcot} & 2026 & \cmark & \cmark & \cmark & \pmark & \xmark & \cmark \\
LightThinker \cite{zhang2025lightthinker} & 2025 & \cmark & \cmark & \cmark & \pmark & \xmark & \cmark \\
Chain-of-Symbol \cite{hu2023cos} & 2023 & \xmark & \xmark & \xmark & \cmark & \xmark & \cmark \\
SymbCoT \cite{xu2024symbcot} & 2024 & \xmark & \xmark & \xmark & \cmark & \xmark & \cmark \\
\midrule
\multicolumn{8}{l}{\textit{Implicit and Latent Reasoning (Sec.~7, 15 methods)}} \\
ICoT-KD \cite{deng2023icotkd} & 2023 & \cmark & \xmark & \cmark & \xmark & \xmark & \pmark \\
ICoT-SI \cite{deng2024implicit} & 2024 & \cmark & \xmark & \cmark & \xmark & \xmark & 0~pass \\
Coconut \cite{hao2024coconut} & 2024 & \cmark & \xmark & \cmark & \cmark & \xmark & \pmark \\
CODI \cite{shen2025codi} & 2025 & \cmark & \xmark & \cmark & \xmark & \xmark & \pmark \\
SoftCoT \cite{xu2025softcot} & 2025 & \cmark & \xmark & \cmark & \pmark & \xmark & \pmark \\
CompCoT-Dense \cite{cheng2024ccot} & 2024 & \cmark & \pmark & \cmark & \xmark & \xmark & \pmark \\
SIM-CoT \cite{wei2025simcot} & 2025 & \cmark & \xmark & \cmark & \xmark & \xmark & \pmark \\
Recurrent \cite{geiping2025recurrent} & 2025 & \cmark & \cmark & \cmark & \pmark & \xmark & \pmark \\
RELAY \cite{yu2025relay} & 2025 & \cmark & \pmark & \cmark & \pmark & \xmark & \pmark \\
LoopLM \cite{zhu2025looplm} & 2025 & \cmark & \cmark & \cmark & \pmark & \xmark & \pmark \\
TaH \cite{fu2025tah} & 2025 & \cmark & \cmark & \cmark & \xmark & \cmark & \pmark \\
T-LoopFormer \cite{yu2026tloopformer} & 2026 & \cmark & \cmark & \cmark & \pmark & \xmark & \pmark \\
MELT \cite{vendrell2026melt} & 2026 & \cmark & \pmark & \cmark & \xmark & \xmark & \pmark \\
Non-AR Loops \cite{garcia2026loops} & 2026 & \cmark & \pmark & \cmark & \pmark & \xmark & \pmark \\
Heima \cite{shen2025heima} & 2025 & \cmark & \xmark & \cmark & \xmark & \xmark & \pmark \\
\bottomrule
\end{tabular}

\vspace{3pt}
\parbox{0.88\linewidth}{\centering\tiny *\cmark: explicit token emission with one forward decode per token (ICoT-SI~\cite{deng2024implicit} absorbs steps into weights with 0 extra passes); \pmark: token count omits hidden latent or looped forward passes (Table~\ref{tab:latent_audit}).}
\end{table}

\begingroup
\linespread{0.88}\selectfont
\setlength{\parskip}{1.0pt}
\subsection{Cross-Modal Extension and Methodological Caveats}
Although text-only LLMs anchor this survey, multimodal reasoning models replicate R1-style overthinking. \textbf{Vision-R1}~\cite{huang2025visionr1} constructs a 200K multimodal CoT cold-start corpus and diagnoses an overthinking optimization problem under GRPO on visual math tasks; its Progressive Thinking Suppression Training (PTST) allows a 7B model to compete with 70B+ Multimodal Large Language Models (MLLMs), and lifts 32B/72B average accuracy by roughly 10\% over base checkpoints. On the representation side, \textbf{R1-Onevision}~\cite{yang2025r1onevision} uses cross-modal formalization to turn visual scenes into structured textual reasoning inputs, outperforming GPT-4o and Qwen2.5-VL across multimodal reasoning benchmarks and showing how structured representation improves cross-modal efficiency. In multimodal latent reasoning, \textbf{Heima}~\cite{shen2025heima} compresses intermediate rationales into compact hidden thinking tokens and analyzes the compression-induced information gap, demonstrating that multimodal reasoning fidelity is preserved when sufficient mutual information is retained.

Three recurring methodological caveats stand out across the surveyed literature: (1) \textbf{inconsistent token accounting}, with $T_{\mathrm{reasoning}}$ and $T_{\mathrm{answer}}$ rarely reported separately; (2) \textbf{heavy benchmark skew toward verifiable mathematics}, with 40 of 43 methods in Table~\ref{tab:method_matrix} evaluated on math (93.0\%), compared with 6 fully evaluated on formal logic and 5 on code generation (plus partial coverage in 16 and 1 via SoT~\cite{aytes2025sot}, respectively); and (3) \textbf{token--compute conflation} in latent reasoning, where reduced explicit token counts are rarely paired with matched FLOPs or wall-clock latency measurements.

% ============================================================
% Section 9: Open Problems and Future Directions
% ============================================================
\vspace{-6pt}
\section{Open Problems and Future Directions}
\label{sec:open}

Several technical bottlenecks continue to limit progress across both explicit and implicit token-efficient reasoning.

\subsection{Standardized Accounting and Compute--Token Decoupling}
Explicit studies rarely separate $T_{\mathrm{reasoning}}$ from $T_{\mathrm{answer}}$, making it hard to tell whether scratchpad compression shifts verbosity into the final response. Likewise, implicit and looped-depth papers often report reduced explicit tokens without matched FLOPs, KV-cache footprint, or wall-clock latency. At a minimum, explicit evaluations should report $(T_{\mathrm{reasoning}}, T_{\mathrm{answer}}, T_{\mathrm{output}})$ with median and 95th-percentile latency at a fixed batch size, while latent or looped evaluations should report $(T_{\mathrm{output}}, k\text{ or }r, \mathrm{FLOPs}, \text{peak KV memory}, \text{latency})$ against a length-controlled explicit baseline such as L1-Max or DEER on identical checkpoints and prompts.

\subsection{Online Estimation of Counterfactual Redundancy}
Equation~\eqref{eq:cf_redundancy} defines redundancy counterfactually, yet practical inference-time detectors rely on local proxies such as confidence spikes, entropy drops, or discourse markers. These signals struggle with delayed payoff, where setup steps appear low-utility until later synthesis, and with miscalibrated confidence, where flawed drafts exit early. Lightweight mid-trajectory estimators trained on multi-step rollout outcomes and calibrated against multi-span ablations rather than single-token perturbations remain an open problem.

\subsection{Balancing Overthinking, Harmful Drift, and Underthinking}
Shortening traces does not uniformly eliminate harmful overthinking, in which trajectories drift away from an already-correct state \cite{caldarella2026harmful}, while sustained length penalties in RL can weaken accuracy--length correlation and push models into underthinking on hard instances \cite{wang2026icr}. A paired diagnostic suite spanning easy, medium, and Olympiad-hard problems (e.g., Level-1 MATH-500 through AIME) plus at least one free-form task can surface both boundaries by reporting outcome efficiency, underthinking score $\xi_{\mathrm{UT}}$, and the rate of correct-to-incorrect flips after the first valid intermediate answer. Objectives that control both boundaries without dataset-specific length heuristics remain open.

\subsection{Evaluation Beyond Verifiable Mathematics}
As Table~\ref{tab:method_matrix} shows, 40 of 43 surveyed methods evaluate on math, leaving formal logic, multi-file software engineering, scientific synthesis, and multilingual tasks under-tested. Until benchmarks cover domains with weaker verifiers and different redundancy profiles, it remains unclear how well current token savings transfer outside arithmetic and competition math.

% ============================================================
% Section 10: Conclusion
% ============================================================
\vspace{-6pt}
\section{Conclusion}

This survey reviewed explicit process-level control, compact and symbolic representations, and implicit or latent architectures for token-efficient reasoning. Taken together, the literature indicates that reasoning length is shaped by training and decoding choices as well as by task difficulty: long traces suffer diminishing or negative returns from overthinking, GRPO length bias, and harmful drift, whereas aggressive shortening increases underthinking errors on harder problems.

Comparing reported savings remains difficult. In explicit methods, unseparated reasoning-versus-answer counts and unmatched model--benchmark pairs limit cross-paper ranking. In implicit and looped methods, fewer emitted tokens do not imply lower FLOPs or memory unless steps are absorbed into model weights or paired with selective routing and shared KV caches.

Future progress depends as much on evaluation practice as on new compression algorithms. Separating $T_{\mathrm{reasoning}}$ from $T_{\mathrm{answer}}$, reporting FLOPs and latency for latent methods, developing online stopping criteria closer to counterfactual utility, and testing beyond verifiable mathematics are concrete steps toward more reliable comparisons.

\endgroup

% ============================================================
% References (89 Verified Citations through December 2026)
% ============================================================

\end{document}